\documentclass{article}

\usepackage[T1]{fontenc}
\usepackage{microtype}
\usepackage{graphicx}
\graphicspath{{figures/}}
\usepackage[export]{adjustbox}
\usepackage{subcaption}
\usepackage{booktabs}
\usepackage{makecell}
\usepackage{csquotes}
\usepackage{float}
\usepackage{placeins}
\usepackage{wrapfig}
\usepackage{pifont}
\usepackage{enumitem}
\usepackage{amsfonts}
\usepackage{nicefrac}
\usepackage{xcolor}

\usepackage{hyperref}

\usepackage[preprint]{icml2027}

\ifdefined\ispreprint\hypersetup{pdfsubject={}}\fi

\usepackage{amsmath}
\usepackage{amssymb}
\usepackage{mathtools}
\usepackage{amsthm}

\usepackage[capitalize,noabbrev]{cleveref}

\usepackage{tikz}
\usetikzlibrary{
  arrows.meta,
  positioning,
  fit,
  backgrounds,
  calc,
  shapes.misc
}

\definecolor{background}{RGB}{221, 199, 179}
\definecolor{linear_color}{RGB}{223, 194, 196}
\definecolor{rmsnorm_color}{RGB}{179, 199, 221}
\definecolor{deltanet_color}{RGB}{139, 160, 221}
\definecolor{conv_color}{RGB}{201, 182, 209}
\definecolor{swiglu_color}{RGB}{159, 141, 121}

\tikzset{
  block/.style={
    draw,
    rounded corners=3pt,
    minimum width=2.5cm,
    minimum height=7mm,
    align=center,
    font=\small
  },
  linear/.style={block, fill=linear_color},
  norm/.style={block, fill=rmsnorm_color},
  swiglu/.style={block, fill=swiglu_color!50},
  deltanet/.style={block, fill=deltanet_color},
  conv/.style={block, fill=conv_color, minimum width=2.0cm},
  act/.style={block, fill=swiglu_color!25, minimum width=2.0cm},
  op/.style={circle, draw, inner sep=1pt},
  arrow/.style={->, thick},
  dashedarrow/.style={->, thick, dashed}
}

\tikzset{
  textnode/.style={
    font=\small,
    align=center,
    inner sep=1pt
  }
}

\pgfdeclarelayer{background}
\pgfsetlayers{background,main}

\theoremstyle{plain}
\newtheorem{theorem}{Theorem}[section]
\newtheorem{proposition}[theorem]{Proposition}

\theoremstyle{definition}

\theoremstyle{remark}

\usepackage[disable,textsize=tiny]{todonotes}

\DeclareMathOperator*{\argmin}{arg\,min}

\icmltitlerunning{The Optimizer Behind the Recurrence: Stability-Aware Learning Rates for Test-Time Training}

\begin{document}

\twocolumn[
  \icmltitle{The Optimizer Behind the Recurrence: \\ Stability-Aware Learning Rates for Test-Time Training}

  \begin{icmlauthorlist}
    \icmlauthor{Yakov Golovanev}{lmu,siemens}
    \icmlauthor{Anastasiia Chaikova}{tum}
    \icmlauthor{Hassan Jbara}{tum}
    \icmlauthor{Volker Tresp}{lmu,siemens,mcml}
    \icmlauthor{Yunpu Ma}{tum,lmu,mcml}
  \end{icmlauthorlist}

  \icmlaffiliation{lmu}{\mbox{LMU Munich}\hspace{0.6em}}
  \icmlaffiliation{tum}{\mbox{Technical University of Munich}\hspace{0.6em}}
  \icmlaffiliation{siemens}{\mbox{Siemens AG}\hspace{0.6em}}
  \icmlaffiliation{mcml}{Munich Center for Machine Learning (MCML)}

  \icmlcorrespondingauthor{Yakov~Golovanev\nobreak}{iakov.golovanev@siemens.com}
  \icmlcorrespondingauthor{Yunpu~Ma\nobreak}{cognitive.yunpu@gmail.com}

  \icmlkeywords{test-time training, linear recurrent models, linear attention, anchored gradient descent, momentum, chunkwise parallelism, convergence analysis, stability-aware learning rate}

  \vskip 0.3in
]

\printAffiliationsAndNotice{\raggedright\hyphenpenalty=10000\exhyphenpenalty=10000 }

\begin{abstract}
  Recent recurrent models, such as TTT~\cite{sun2025learninglearntesttime} and Titans~\cite{behrouz2024titanslearningmemorizetest}, frame their state update as test-time optimization, achieving strong performance but lacking a theoretical understanding of how their internal optimizer configuration affects model quality.
  We analyze the convergence of the internal optimizers underlying these models, comparing gradient descent and momentum variants, characterizing how chunk size constrains the stable learning rate range, and revealing a direct connection between optimizer convergence properties and downstream model performance.
  This enables optimizer-informed architecture design, where model configurations are guided by theoretical stability guarantees rather than empirical search.
  Imposed on each chunk, these guarantees give the stability-aware step, an internal learning rate computed from the keys of the chunk, which matches or outperforms the best value found by grid search in language modeling, for both optimizers, with and without the decay gate, at every chunk size.
  We validate these findings on synthetic tasks and language modeling at 370M parameters, showing that the predicted stability landscapes match real pretraining behavior and establishing convergence analysis as a practical tool for designing future TTT-based recurrent models.
\end{abstract}

\section{Introduction}
\label{sec:intro}

Softmax attention~\cite{bahdanau2016neuralmachinetranslationjointly, vaswani2017attentionneed} underlies most recent sequence models, enabling in-context learning~\cite{brown2020languagemodelsfewshotlearners}, multi-hop reasoning~\cite{wei2023chainofthoughtpromptingelicitsreasoning}, and long-range modeling~\cite{dai2019transformerxlattentivelanguagemodels,beltagy2020longformerlongdocumenttransformer}, but its quadratic time and linear memory in sequence length motivate efficient alternatives such as sparse attention~\cite{child2019generatinglongsequencessparse,beltagy2020longformerlongdocumenttransformer}, multi-query attention~\cite{shazeer2019fasttransformerdecodingwritehead}, and multi-head latent attention~\cite{deepseekai2024deepseekv2strongeconomicalefficient}.
Linear attention~\cite{katharopoulos2020transformersrnnsfastautoregressive} removes both costs with a recurrent state and was followed by Retentive Network~\cite{sun2023retentivenetworksuccessortransformer}, Mamba~\cite{gu2024mambalineartimesequencemodeling}, Gated Linear Attention~\cite{yang2024gatedlinearattentiontransformers}, xLSTM~\cite{beck2024xlstmextendedlongshortterm}, DeltaNet~\cite{schlag2021lineartransformerssecretlyfast,yang2025parallelizinglineartransformersdelta}, Gated DeltaNet~\cite{yang2025gateddeltanetworksimproving}, RWKV~\cite{peng2025rwkv7gooseexpressivedynamic}, and many others, which, unlike classical recurrent architectures~\cite{6795963,chung2014empiricalevaluationgatedrecurrent}, are parallelized across the sequence by parallel scan~\cite{Blelloch1990PrefixSA} or chunkwise computation~\cite{sun2023retentivenetworksuccessortransformer,yang2025parallelizinglineartransformersdelta}.

With many of these models having different forms of recurrent updates, their design choices often look arbitrary and are only backed by empirical performance. Several perspectives have been proposed to formalize the design process, including Fast Weight Programmers~\cite{Schmidhuber1992LearningTC}, state-space duality~\cite{dao2024transformersssmsgeneralizedmodels}, and the test-time regression perspective~\cite{liu2024longhornstatespacemodels,wang2025testtimeregressionunifyingframework}, which reframes recurrent models as meta-modules for solving optimization problems. The latter reveals a connection between recurrent models and online gradient descent~\cite{yang2025gateddeltanetworksimproving,vonoswald2025mesanetsequencemodelinglocally}, so that optimization theory can explain existing models and formulate new ones.

Building on this perspective, test-time training (TTT) layers~\cite{sun2025learninglearntesttime} implement the recurrence via online gradient descent training an internal model that represents the hidden state.
Later works~\cite{behrouz2024titanslearningmemorizetest,behrouz2025itsconnectedjourneytesttime,behrouz2025atlaslearningoptimallymemorize,zhang2025testtimetrainingright} extend it with more advanced optimizers such as momentum~\cite{Polyak1964}, Adam~\cite{kingma2017adammethodstochasticoptimization}, or Muon~\cite{jordan2024muon}, alternative internal objectives, more expressive internal models, and other primitives such as sliding window attention~\cite{beltagy2020longformerlongdocumenttransformer}.

However, since the gradient of the test-time objective can depend non-linearly on past hidden states, precluding the parallelization used for linear attention or DeltaNet, TTT layers~\cite{sun2025learninglearntesttime} use mini-batch gradient descent with all gradients inside a chunk taken at the state from its start, which we call \emph{anchored gradient descent}.
This approximation degrades with larger mini-batches (or chunks), which raises the perplexity of the model~\cite{sun2025learninglearntesttime}.

While other works address this with a larger state size~\cite{zhang2025testtimetrainingright}, hierarchical updates~\cite{li2025tntimprovingchunkwisetraining}, or normalization of the state after each update and sliding window attention~\cite{zhang2025testtimetrainingright}, the choice of the \emph{internal learning rate}, the step size of the internal optimizer, remains empirical across all prior work.
In TTT layers, it is a learned gate multiplied by a \emph{base learning rate}, a hyperparameter that TTT~\cite{sun2025learninglearntesttime} selects from a coarse grid as the largest stable value. Titans~\cite{behrouz2024titanslearningmemorizetest} does not discuss the choice, and LaCT~\cite{zhang2025testtimetrainingright} reports that Muon makes the model less sensitive to the learning rate scale but initializes the corresponding gate empirically.
Why certain configurations are stable and how the internal learning rate should scale with the chunk size remain theoretically unexplained, raising the question:

\begingroup\setlength{\topsep}{2pt}\setlength{\partopsep}{0pt}
\begin{center}
\begin{tikzpicture}
\node[draw={rgb,255:red,113;green,103;blue,193}, line width=1.5pt, fill={rgb,255:red,201;green,182;blue,209}, rounded corners=8pt, inner sep=0pt, minimum height=1.6cm, minimum width=0.96\columnwidth] (box) at (0,0) {};
\begin{scope}[shift={([xshift=0.405*\columnwidth]box.center)}]
  \fill[fill={rgb,255:red,255;green,227;blue,203}, rounded corners=3pt]
    (-0.4,-0.45) rectangle (0.5,0.45);
  \draw[gray, semithick, -Stealth] (-0.3,-0.35) -- (0.45,-0.35) node[right, font=\tiny] {};
  \draw[gray, semithick, -Stealth] (-0.3,-0.35) -- (-0.3,0.35) node[above, font=\tiny] {};
  \draw[color={rgb,255:red,50;green,140;blue,80}, line width=1.2pt, smooth, tension=0.7]
    plot coordinates {(-0.15,0.05) (-0.03,-0.05) (0.08,-0.12) (0.2,-0.18) (0.3,-0.21) (0.38,-0.23)};
  \draw[red!70!black, line width=1.2pt, smooth]
    plot coordinates {(-0.15,0.05) (0.0,-0.02) (0.12,0.05) (0.24,0.18) (0.33,0.33)};
\end{scope}
\node[text width=0.75\columnwidth, align=center, anchor=center] at ([xshift=-0.075*\columnwidth]box.center) {
\emph{Can classical convergence analysis explain --- and guide --- the design of optimization-based recurrent layers?}
};
\end{tikzpicture}
\end{center}
\endgroup
We focus on the theoretical properties of the underlying optimization methods themselves --- analyzing how internal learning rates, chunk sizes, and other algorithm-specific hyperparameters interact to determine convergence behavior.
This analysis complements these approaches and applies regardless of the normalization or architecture on top.

\textbf{Our contributions are:} {\small\ding{182}}~a convergence analysis of anchored optimizers used in TTT-like models, which explains previously empirical configuration choices and can be applied to other optimizers as TTT architectures adopt them; {\small\ding{183}}~the stability-aware step, an internal learning rate set per chunk from these stability conditions, which removes the search over this hyperparameter and matches or outperforms grid search in language modeling, for both optimizers, with and without the decay gate; and {\small\ding{184}}~demonstration that optimizer convergence properties translate directly to downstream performance on both synthetic tasks and language modeling, and that the quantities of the analysis, measured in the trained models, help explain how the decay gate changes the cost of larger chunks.
\ificmlshowauthors Code will be available at \url{https://github.com/yaggg/stability-aware-ttt}.\fi

\section{Background}

\subsection{Attention variants}

Softmax attention~\cite{bahdanau2016neuralmachinetranslationjointly, vaswani2017attentionneed} computes, for inputs $x_1, \dots, x_L \in \mathbb{R}^n$ with queries $q_t = W_q x_t$, keys $k_t = W_k x_t$ and values $v_t = W_v x_t$, where $W_q, W_k \in \mathbb{R}^{d_k \times n}$ and $W_v \in \mathbb{R}^{d_v \times n}$, outputs $o_t$ that are softmax-weighted sums of the past values, requiring $O(L)$ memory and $O(L^2)$ time.
Linear attention~\cite{katharopoulos2020transformersrnnsfastautoregressive} replaces the softmax kernel with a feature map, enabling the output to be rewritten in terms of a recurrent state $S_t = S_{t-1} + v_t k_t^\top \in \mathbb{R}^{d_v \times d_k}$ with output $o_t = S_t q_t$~\cite{mao2022finetuningpretrainedtransformersdecaying,qin2022devillineartransformer}.
However, linear attention has limited capacity~\cite{schlag2021lineartransformerssecretlyfast,wang2025testtimeregressionunifyingframework} and cannot remove outdated associations~\cite{yang2024gatedlinearattentiontransformers}.
Gating~\cite{sun2023retentivenetworksuccessortransformer, beck2024xlstmextendedlongshortterm, dao2024transformersssmsgeneralizedmodels, gu2024mambalineartimesequencemodeling,yang2024gatedlinearattentiontransformers} improves capacity,
but it still corresponds to suboptimal solutions from the test-time regression perspective~\cite{wang2025testtimeregressionunifyingframework} and can underperform on tasks requiring state tracking~\cite{siems2025deltaproductimprovingstatetrackinglinear}.
This motivated the more expressive delta rule~\cite{schlag2021lineartransformerssecretlyfast, yang2025parallelizinglineartransformersdelta}, the LMS algorithm of adaptive filtering~\cite{widrow1960adaptive}.

\subsection{Modern RNNs from the test-time regression perspective}
\label{sec:ttr-perspective}

Recurrent model design can be framed as solving a test-time regression problem~\cite{wang2025testtimeregressionunifyingframework}:
\begin{equation}
\argmin_f \sum_{i = 1}^t \gamma_i \ell_i{\left( f \right)}.
\label{eqn:test-time-objective}
\end{equation}
Here, the solution is defined by the choice of the step loss function $\ell_t$, the importance weights $\gamma_t$, the function class to choose the solution $f$ from, and the optimization algorithm used to find it. This general formulation allows deriving recurrent models based on global optimization objectives, such as MesaNet~\cite{vonoswald2025mesanetsequencemodelinglocally} and LLA~\cite{zuo2025locallinearattentionoptimal}, as well as previously discussed models that were initially motivated from different perspectives.
Consider a matrix state $S \in \mathbb{R}^{d_v \times d_k}$ with the objective:
\begin{equation}
\argmin_S \,\frac{1}{2}\left\Vert Sk_t - v_t\right\Vert^2_2.
\label{eqn:l2-objective}
\end{equation}
This corresponds to $\gamma_i = 0$ for $i < t$ and $\gamma_t = 1$. Applying one step of stochastic gradient descent (SGD) with internal learning rate $\theta_t$, starting from $S_{t - 1}$, results in:
\begin{align}
S_t & = S_{t - 1} - \theta_t  \nabla_S \frac{1}{2}\left\Vert Sk_t - v_t\right\Vert^2_2 \bigr|_{S= S_{t-1}} \notag \\
& = S_{t - 1} - \theta_t \left(S_{t - 1} k_t - v_t\right) k_t^\top,
\label{eqn:delta-update}
\end{align}
which is precisely the delta update rule~\cite{schlag2021lineartransformerssecretlyfast,yang2025parallelizinglineartransformersdelta}.
Multiplying the state by a decay gate $\alpha_t \in (0, 1)$ before the gradient step recovers the generalized delta update used in Gated DeltaNet~\cite{yang2025gateddeltanetworksimproving}.
More generally, TTT~\cite{sun2025learninglearntesttime} replaces the linear map $S k_t$ by a model $f(k_t; S)$, updated by the same gradient step and read out as $o_t = f(q_t; S_t)$: TTT-Linear corresponds to \eqref{eqn:delta-update}, and TTT-MLP uses a two-layer MLP. TTT and our models set $\theta_t = \lambda \sigma_t$, with the base learning rate $\lambda$ and a learned gate $\sigma_t \in (0, 1)$ computed from the input. Following TTT, Titans~\cite{behrouz2024titanslearningmemorizetest} used gradient descent with momentum~\cite{Polyak1964} and ATLAS~\cite{behrouz2025atlaslearningoptimallymemorize} used Muon~\cite{jordan2024muon} and an objective \eqref{eqn:test-time-objective} with nonzero importance weights $\gamma_i$ over a window of past tokens.
Their efficient parallel computation makes the gradients stale, which may limit their advantage.

\subsection{Parallel implementation of efficient RNNs}
Both softmax and linear attention can be computed fully in parallel with $O(L^2)$ time and memory.
Chunkwise parallel computation~\cite{yang2024gatedlinearattentiontransformers} splits the sequence into chunks of size $C$, computes the outputs of each chunk in parallel and passes the state to the next chunk, with $O(LC)$ time and $O(C^2)$ memory, and recovers the fully sequential and fully parallel forms for $C = 1$ and $C = L$, respectively.
We write $K_{[k]} \in \mathbb{R}^{C \times d_k}$ for the keys of chunk $k$.

However, not all update rules allow such efficient parallelization.
TTT layers~\cite{sun2025learninglearntesttime} address this with anchored gradient descent, which computes all gradients within a chunk w.r.t.\ the hidden state at the chunk boundary, the anchor.
For a linear internal model, this is the block LMS algorithm of adaptive filtering~\cite{clark1981block}.
Unlike exact chunkwise parallelization based on the UT transform~\cite{yang2025parallelizinglineartransformersdelta}, this approximation degrades with larger chunks~\cite{sun2025learninglearntesttime}, since gradients computed at a stale anchor lose accuracy further into the chunk.

Other optimizers lack this simple parallel form. Titans~\cite{behrouz2024titanslearningmemorizetest} suggests a parallel scan within each chunk, as in Mamba~\cite{gu2024mambalineartimesequencemodeling}, which either limits the state size or increases memory use and lowers GPU utilization.
Appendix~\ref{appendix:appendix-c} computes both anchored GD and momentum with matrix multiplications.

\section{Methods}

We focus on TTT-like models that use the objective \eqref{eqn:test-time-objective} restricted to the current token and anchored gradient descent variants for efficient parallelization~\cite{sun2025learninglearntesttime}.

\subsection{Simplified analysis}
\label{sec:analysis}

We analyze anchored GD, as used in TTT layers~\cite{sun2025learninglearntesttime}, and anchored momentum in a simplified setting, showing how chunk size and internal learning rate determine their stability and convergence.

\subsubsection{Problem formulation}
\label{sec:problem-formulation}

Consider a sequence of data points $\left(x_t, y_t\right)_{t=1,2,\dots}$ generated by $y_t = {m^\star}^\top x_t + \varepsilon_t$, where $x_t \in \mathbb{R}^d$ is the input, $y_t \in \mathbb{R}$ is the scalar target, $m^\star \in \mathbb{R}^d$ is the true parameter vector, and $\varepsilon_t$ is zero-mean observation noise independent of $x_t$.
We assume a time-independent expected Hessian $\mathbf{H} = \mathbb{E}[x_t x_t^\top]$, which does not depend on the earlier data points, with eigenvalues $0 < \lambda_{\min} \leq \lambda_{\max}$ and condition number $\kappa = \lambda_{\max}/\lambda_{\min}$.
The per-example loss is:
\begin{equation}
    \ell{\left(m; x_t, y_t\right)} = \frac{1}{2}{\left(m^\top x_t - y_t\right)}^2.
    \label{eqn:theoretical-loss}
\end{equation}
We use a scalar output for analytical tractability. The results extend to multi-dimensional outputs, which decouple into independent scalar regressions.

\subsubsection{Anchored gradient descent}
The proofs of the propositions below are in Appendix~\ref{appendix:appendix-a}.
\begin{proposition}\label{prop:anch-gd-convergence}
Consider anchored GD with chunk size $C$, where $k$ is the chunk index and $x_{t}^{(k)}, y_{t}^{(k)}$ are the $t$-th input and target in the chunk:
\begin{equation}
m^{(k)}_{t + 1} = m^{(k)}_t - \theta \nabla_m \ell\left(m^{(k)}; x_{t}^{(k)}, y_{t}^{(k)}\right).
\end{equation}
The worst-case per-chunk convergence rate\footnote{The per-chunk error contraction factor for the slowest-converging eigendirection.} and the optimal iteration complexity\footnote{The number of steps required to reduce the error below $\epsilon$.} are
\begin{equation}
\rho^{\mathrm{(anch)}}_{\mathrm{GD}}
= \max_{\lambda\in[\lambda_{\min},\lambda_{\max}]} \big| 1 - \theta C \lambda \big|, \;\;
N^{\mathrm{(anch)}}_{\mathrm{GD}}
= O{\left( \kappa\right)},
\end{equation}
and the expected error contracts if and only if $\theta C \lambda_{\max} < 2$.
\end{proposition}
This rate coincides with the per-step rate of gradient descent with step $\theta C$~\cite{nesterov2018lectures}, and its stability condition is that of block LMS~\cite{clark1981block}.

\subsubsection{Anchored momentum}

We derive the same quantities for anchored momentum, which is used in~\citet{behrouz2024titanslearningmemorizetest, behrouz2025itsconnectedjourneytesttime, behrouz2025atlaslearningoptimallymemorize}.
\begin{proposition}\label{prop:anch-spectrum}
Consider anchored momentum with ${\eta \in (0, 1)}$ and chunk size $C \geq 2$, where $k$ is the chunk index and $x_{t}^{(k)}, y_{t}^{(k)}$ are the $t$-th input and target in the chunk:
\begin{align}
s^{(k)}_t &= \eta s^{(k)}_{t-1}-\theta  \nabla_m \ell\left(m^{(k)}; x_{t}^{(k)}, y_{t}^{(k)}\right), \label{eqn:momentum-s} \\
m^{(k)}_t &= m^{(k)}_{t-1} + s^{(k)}_t.
\label{eqn:momentum-equations}
\end{align}
Let $e^{(k)} = m^{(k)} - m^\star$ and $s^{(k)}$ be the error and momentum state at the beginning of chunk $k$.
Taking the expectation over $x_{t}^{(k)}, \varepsilon_{t}^{(k)}$ within the chunk, the chunk-to-chunk dynamics along each eigenvector of $\mathbf{H}$ with eigenvalue $\lambda$ are
\begin{align}
\begin{pmatrix} e^{(k+1)} \\ s^{(k+1)} \end{pmatrix} &\underset{\mathbb{E}_{x,\varepsilon}}{=} A^{\mathrm{(anch)}}_{\mathrm{mom}}(\lambda) \begin{pmatrix} e^{(k)} \\ s^{(k)} \end{pmatrix}, \notag \\
A^{\mathrm{(anch)}}_{\mathrm{mom}}(\lambda) &= \begin{pmatrix} 1 - \gamma^{\mathrm{(anch)}}_{\mathrm{mom}}\lambda & \nu \\[4pt] -\theta\frac{\nu}{\eta}\lambda & \eta^C \end{pmatrix}
\end{align}
The worst-case per-chunk convergence rate and the iteration complexity are
\begin{align}
   \rho^{\mathrm{(anch)}}_{\mathrm{mom}} &= \max_{\lambda\in[\lambda_{\min},\lambda_{\max}]} \max{\left( \left| \mu_1(\lambda)\right|, \left| \mu_2(\lambda)\right| \right)}, \notag \\
N^{\mathrm{(anch)}}_{\mathrm{mom}}
&= O{\left( \kappa\right)},
\end{align}
where $\nu = \eta\frac{1-\eta^C}{1-\eta}$, $\gamma^{\mathrm{(anch)}}_{\mathrm{mom}} = \theta\frac{C-\nu}{1-\eta}$, and $\mu_1(\lambda), \mu_2(\lambda)$ are the eigenvalues of $A^{\mathrm{(anch)}}_{\mathrm{mom}}(\lambda)$.
\end{proposition}
While classical momentum achieves $O(\sqrt{\kappa})$ iteration complexity~\cite{Polyak1964} compared to $O(\kappa)$ for gradient descent, the anchoring eliminates this advantage:
the proof of Proposition~\ref{prop:anch-spectrum} shows that no choice of stable hyperparameters recovers the accelerated rate, leaving both methods at the $O(\kappa)$ complexity of gradient descent.
Nevertheless, anchored momentum achieves a better convergence rate:

\begin{proposition}[Comparison of convergence rates]
\label{prop:momentum-advantage}
For any $\eta \in (0,1)$ and $C > 1$, there exist step sizes $\theta$ for anchored momentum such that:
\begin{equation}
\rho^{\text{(anch)}}_{\text{mom}} = 1 - \frac{2}{\kappa} - \frac{\varepsilon C}{1-\eta}\,\lambda_{\min} + O{\left(\frac{1}{\kappa^2}\right)}
< \rho^{\text{(anch)}}_{\text{GD}},
\end{equation}
for a sufficiently small $\varepsilon > 0$ and large $\kappa$.
\end{proposition}

The proof shows that momentum can be stable when ${\theta C/(1-\eta)}$, the step of anchored GD amplified by the factor ${1/(1-\eta)}$ of momentum~\cite{yuan2016momentum}, exceeds the bound $2/\lambda_{\max}$ of anchored GD, yielding a strictly better rate.
This explains the advantage of anchored momentum observed on synthetic tasks and in language modeling.

\subsection{Validation on a synthetic task}
\label{sec:validation-synthetic}
\begin{figure}[t!]
  \centering
  \includegraphics[width=2.7in]{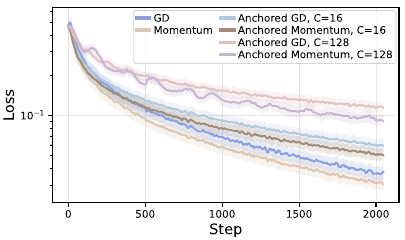}
  \caption{
    Loss curves for online and anchored optimization methods on the $W^\star$ reconstruction task, with hyperparameters tuned to minimize the final training loss. The best setting of anchored momentum at $C = 128$ lies close to the edge of the stable region, where its loss fluctuates.
  }
  \label{fig:synthetic-curves}
\end{figure}

\begin{figure}[t!]
  \centering
  \includegraphics{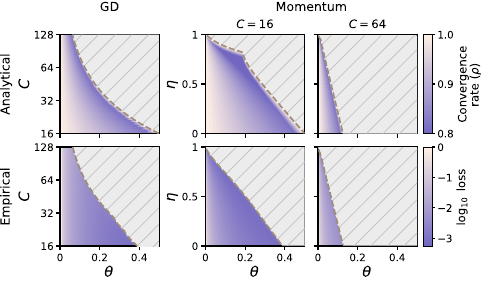}
  \caption{
    Analytical worst-case convergence rate $\rho$ (top) and final loss on the synthetic task (bottom), with dashed lines marking the stability boundary, for anchored GD over $\theta$ and $C$ and for anchored momentum over $\theta$ and $\eta$.
    Grey marks diverging configurations.
  }
  \label{fig:anchored-gd-summary}
\end{figure}

We now demonstrate how the derived results manifest in practice in a synthetic regression task, and explore more complex interactions between anchored algorithm hyperparameters that were outside of the scope of the simplified setting above.
Each sequence follows $x_{t+1} = W^\star x_t$ with a random orthogonal $W^\star$, as in the task of~\citet{vonoswald2024uncoveringmesaoptimizationalgorithmstransformers}, and the internal model regresses $x_{t+1}$ on $x_t$ online. Unlike in Section~\ref{sec:problem-formulation}, consecutive inputs are correlated, so the task also tests the predictions beyond the assumptions of the analysis.
Inputs and targets have $d = 32$ dimensions and are rescaled to a condition number $\kappa$ of $\mathbf{H}$, $10$ in Figure~\ref{fig:anchored-gd-summary} and $1{,}000$ in Figures~\ref{fig:synthetic-curves} and~\ref{fig:synthetic-oscillations}, with sequences of $2{,}048$ tokens, as detailed in Appendix~\ref{appendix:appendix-b}.
In Figure~\ref{fig:synthetic-curves}, we compare anchored methods against their online counterparts to assess the gap introduced by anchoring.
Anchored momentum, used in Titans~\cite{behrouz2024titanslearningmemorizetest}, consistently outperforms anchored GD, and it can achieve
lower loss at various step sizes by adjusting $\eta$, which is important in practice where these parameters are data-dependent.

\begin{figure}[t!]
  \centering
  \includegraphics[width=2.7in]{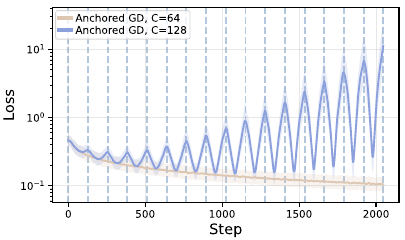}
  \caption{
    Anchored GD with $C=128$ exhibits within-chunk loss oscillations that grow over time, while $C=64$ with the same $\theta$ does not diverge. Dashed lines mark chunk boundaries.
  }
  \label{fig:synthetic-oscillations}
\end{figure}

The quality degradation of anchored methods with larger $C$, noted in~\citet{sun2025learninglearntesttime}, can be better understood with our analysis: larger chunks cause the gradient estimate to diverge from the true gradient, leading to loss oscillations at the chunk frequency, as shown in Figure~\ref{fig:synthetic-oscillations}.
In Figure~\ref{fig:anchored-gd-summary}, we show analytical convergence rates alongside empirical final loss for different combinations of $C$, $\theta$, and $\eta$.
For $C < d$, the analytical boundary overestimates the largest stable $\theta$, as Figure~\ref{fig:anchored-gd-summary} shows for $d = 32$ and Figure~\ref{fig:synthetic-dims} for other dimensions. A chunk maps the error by $\mathbf{I} - \theta C\mathbf{H}$ in expectation, which gives the bound $\theta < 2/(C\lambda_{\max})$ of Proposition~\ref{prop:anch-gd-convergence}, while for its own inputs it maps it by $\mathbf{I} - \theta\sum_t x_t x_t^\top$, which requires $\theta < 2/\lambda_{\max}(\sum_t x_t x_t^\top)$. Since $\mathbb{E}\,\lambda_{\max}(\sum_t x_t x_t^\top) \geq \mathbb{E}\max_t \|x_t\|^2 \geq \operatorname{tr}\mathbf{H} > C\lambda_{\max}$ for $C < \operatorname{tr}\mathbf{H}/\lambda_{\max} \leq d$, the stable range of $\theta$ shrinks at least for these $C$.

The key observation is that for a fixed chunk size, the loss is minimized at the largest step size that does not cause instability, next to the edge of the stable region in each panel of Figure~\ref{fig:anchored-gd-summary}, while very small $\theta$ prevents learning regardless of $C$.
Smaller chunk sizes widen the stable range, so to benefit from smaller $C$ the step size should be increased accordingly.
This is consistent with the superior performance of DeltaNet~\cite{yang2025parallelizinglineartransformersdelta}, which implements
online gradient descent with $C=1$ over models based on anchored GD with $C > 1$, like TTT-Linear~\cite{sun2025learninglearntesttime}.
At the same time, anchored momentum lies between anchored GD and online GD, and its advantage over anchored GD can be
attributed to Proposition~\ref{prop:momentum-advantage} and the structure of the convergence region in Figure~\ref{fig:anchored-gd-summary}.

\subsection{Implications for language model design}
\label{sec:implications}

The simplified analysis in Section~\ref{sec:analysis} assumes a linear model with a stationary expected Hessian $\mathbf{H}$.
Real language models differ: the objective changes at every token, the model includes non-linear components (SwiGLU MLPs, causal convolutions), and the internal learning rate is modulated by learned, data-dependent gates.
Nevertheless, the analysis remains predictive for three reasons:

\begin{enumerate}[leftmargin=*, itemsep=2pt, topsep=2pt]
\item \textbf{Shared optimization structure.} At each token, a TTT layer regresses $v_t$ on $k_t$, as the synthetic task of Section~\ref{sec:validation-synthetic} regresses $x_{t+1}$ on $x_t$, so the key covariance $\mathbb{E}[k_t k_t^\top]$ plays the role of $\mathbf{H}$, and its condition number $\kappa$ controls the rates in Propositions~\ref{prop:anch-gd-convergence}--\ref{prop:momentum-advantage}.

\item \textbf{The base learning rate bounds the internal learning rate.} Since $\theta_t = \lambda \sigma_t \leq \lambda$, a layer without the decay gate is stable if the conditions of Section~\ref{sec:analysis} hold at $\lambda$. The decay gate changes these conditions, as described in Section~\ref{sec:derived-step}, and its parameterization affects the stable range, as discussed in Section~\ref{sec:discussion}~{\small\ding{185}}.

\item \textbf{Key normalization bounds the input scale.} The $L_2$ normalization of the keys of each head, described in Section~\ref{sec:architecture}, sets $\|k_t\| = 1$, so that $\operatorname{tr}\mathbb{E}[k_t k_t^\top] = 1$ and its $\lambda_{\max} \leq 1$, and the stability conditions from Section~\ref{sec:analysis} remain satisfiable with a fixed learning rate.
\end{enumerate}

\begin{figure}[t!]
  \centering
  \includegraphics{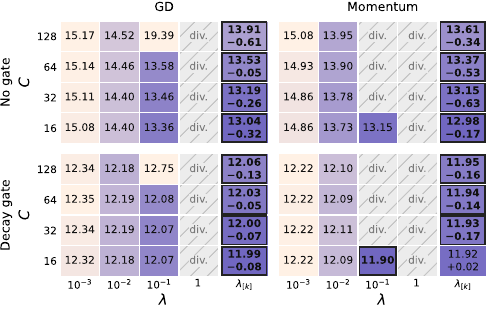}
  \caption{
    Language modeling counterpart of Figure~\ref{fig:anchored-gd-summary}: held-out perplexity of anchored GD and momentum, without and with the decay gate, over $C$ and $\lambda$, lower is better. The last column replaces $\lambda$ by the stability-aware $\lambda_{[k]}$ of Section~\ref{sec:derived-step}, with its difference from the best $\lambda$ at the same $C$ below each value, and boxes mark the best cell at each $C$.
    Grey marks diverging configurations.
  }
  \label{fig:lm-landscape}
\end{figure}

The convergence regions of Figure~\ref{fig:anchored-gd-summary} are therefore guarantees for the simplified setting and design rules for language models, in which the stability-aware step of Section~\ref{sec:derived-step} enforces the stability condition in every chunk.

\begin{figure*}[t!]
  \centering
  \includegraphics{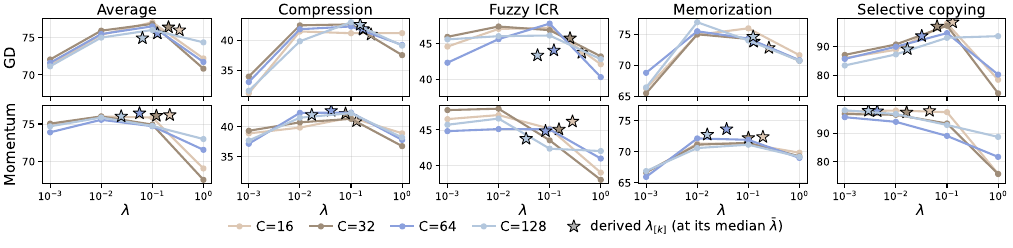}
  \caption{
    MAD scores of anchored GD and anchored momentum without the decay gate over base learning rates $\lambda$ for each chunk size $C$, as in Table~\ref{table:mad-comparison-ttt}, omitting ICR and Noisy ICR, whose scores are near $100$ in most settings. Stars mark the stability-aware $\lambda_{[k]}$, placed at its median $\bar\lambda$ in that task, and at the median over tasks in the Average panel.
  }
  \label{fig:mad-summary}
\end{figure*}

\subsection{A stability-aware internal learning rate}
\label{sec:derived-step}

Reason \textbf{2} above uses $\lambda$ as an upper bound on the internal learning rate, so $\lambda$ must be conservative enough for every chunk in the corpus and every attention head, and it must be searched for each $C$.
By Proposition~\ref{prop:anch-gd-convergence}, a chunk maps the error by $\mathbf{I} - \theta C\mathbf{H}$ in expectation and contracts it exactly when $\theta C\lambda_{\max} < 2$.
Estimating $\mathbf{H}$ from chunk $k$ as $K_{[k]}^\top K_{[k]}/C$ replaces $C\lambda_{\max}$ with $\lambda_{\max}(K_{[k]}^\top K_{[k]})$, giving
\begin{equation}
\theta\, \lambda_{\max}\big(K_{[k]}^\top K_{[k]}\big) < 2 .
\label{eqn:chunk-stability}
\end{equation}
By Reason \textbf{2}, imposing \eqref{eqn:chunk-stability} at $\theta = \lambda$ gives the per-chunk base learning rate
\begin{equation}
\lambda_{[k]} = \frac{c}{\lambda_{\max}\big(K_{[k]}^\top K_{[k]}\big)}, \qquad c < 2.
\label{eqn:derived-step}
\end{equation}
We call $\lambda_{[k]}$ the stability-aware step.
Since $\theta_t = \lambda_{[k]} \sigma_t \leq \lambda_{[k]}$, $c$ bounds the step of every token in the chunk.
We fix $c = 1.9$, close to the value at which anchored GD without the decay gate converges fastest for ill-conditioned keys, as derived in Appendix~\ref{appendix:derived-step-impl}.

With momentum, the chunk maps the error and the momentum state by $A^{\mathrm{(anch)}}_{\mathrm{mom}}$ of Proposition~\ref{prop:anch-spectrum} in expectation, whose eigenvalues lie inside the unit disk exactly when the conditions \eqref{eqn:jury} hold.
The two that depend on the step, \eqref{eqn:jury-first}, which limits the momentum passed on to the next chunk, and \eqref{eqn:jury-third}, each rearrange into a bound of the form \eqref{eqn:derived-step}, and the step is the smaller of the two.
With a different $\eta_t$ at each position, we use stricter forms of both conditions, each of which bounds $\lambda_{\max}$ of a single weighted sum of $k_t k_t^\top$ and keeps each chunk stable, as shown in Appendix~\ref{appendix:derived-step-impl}.

The stability-aware step also applies with a decay gate $\alpha_t$, which multiplies the state at every position.
The decay reweights the keys in \eqref{eqn:chunk-stability} and replaces its bound $2$ with $1 + P$, where $P = \prod_t \alpha_t$, so \eqref{eqn:derived-step} holds with $c(1 + P)/2$ in place of $c$ in both methods, as derived in Appendix~\ref{appendix:derived-step-impl}.

Computing the output $o_t$ with the step $\lambda_{[k]}$ would require the keys $k_r$ for $r > t$, since $\lambda_{[k]}$ depends on every key of chunk $k$.
We therefore apply it through its per-head running mean $\bar\lambda$, which is updated during training and fixed at inference.
For the steps $\theta_t = \sigma_t \bar\lambda$, $\lambda_{\max}\big(\sum_t \theta_t k_t k_t^\top\big) \leq \max_t \theta_t\, \lambda_{\max}\big(K_{[k]}^\top K_{[k]}\big)$, which is at most $c$ when $\max_t \theta_t \leq \lambda_{[k]}$.
In the other chunks, we clip $\bar\lambda$ at $\lambda_{[k]} / \max_s \sigma_s$ so \eqref{eqn:chunk-stability} always holds.
Outputs use $\sigma_t \bar\lambda$, and the state update uses
\begin{equation}
\theta_t = \sigma_t \min\Big(\bar\lambda,\ \frac{\lambda_{[k]}}{\max_{s \in [k]} \sigma_s}\Big),
\label{eqn:mean-step}
\end{equation}
which equals $\sigma_t \bar\lambda$ in most chunks of the trained models, as shown in Table~\ref{table:clip-binds}.
Since $K_{[k]}^\top K_{[k]}/C$ estimates $\mathbf{H}$, $\lambda_{[k]}$ approaches $c / (C \lambda_{\max})$ for large $C$, which recovers the scaling $\theta \propto 1/C$ implied by Proposition~\ref{prop:anch-gd-convergence}.
In practice, $\lambda_{\max}$ in \eqref{eqn:derived-step} is replaced by an upper bound computed from $K_{[k]} K_{[k]}^\top$, and a fixed per-head offset of the logits of $\sigma_t$ lowers the gate, as detailed in Appendix~\ref{appendix:derived-step-impl}.

\subsection{Model architecture}
\label{sec:architecture}

We follow the block structure of Gated DeltaNet~\cite{yang2025gateddeltanetworksimproving}, with linear projections for queries, keys, and values, short causal convolutions, $L_2$ normalization of queries and keys, and SwiGLU MLPs, as outlined in Figure~\ref{fig:model-architecture} and Table~\ref{table:arch-hyperparams}.
The chunkwise parallel computation of both methods, which we implement as Triton kernels following \textsc{FlashLinearAttention}~\cite{yang2024fla}, is detailed in Appendix~\ref{appendix:appendix-c}.
Larger $C$ reduces the number of sequential state updates while enabling parallelism within each chunk~\cite{yang2024gatedlinearattentiontransformers, sun2025learninglearntesttime}. With our kernels, throughput increases up to $C=64$, as shown in Table~\ref{table:throughput}.
The stability-aware $\lambda_{[k]}$ of Section~\ref{sec:derived-step} lowers this throughput by $2.1\%$ on average over these settings and by at most $5.9\%$, for anchored momentum at $C = 128$.

\section{Empirical study}
\label{sec:empirical-study}

We test the predictions of Section~\ref{sec:analysis} on the MAD benchmark and in language modeling, and compare the stability-aware $\lambda_{[k]}$ with the searched $\lambda$. The models differ only in the internal optimizer, so the experiments measure its effect on model quality rather than propose a new architecture.

\subsection{MAD benchmark}
We first evaluate anchored GD and anchored momentum without the decay gate on the Mechanistic Architecture Design (MAD)~\cite{poli2024mechanisticdesignscalinghybrid} synthetic task suite over the grid of $C \in \{16, 32, 64, 128\}$ and $\lambda \in \{0.001, 0.01, 0.1, 1\}$ and with the stability-aware $\lambda_{[k]}$, as shown in Figure~\ref{fig:mad-summary} and Table~\ref{table:mad-comparison-ttt}.
The scores follow the convergence landscape of Figure~\ref{fig:anchored-gd-summary}: at every $C$ they are lower at both ends, $\lambda = 0.001$ and $\lambda = 1$, and the best $\lambda$ is smaller for momentum, $0.01$, than for GD, $0.1$, consistent with the larger effective step of anchored momentum in Proposition~\ref{prop:anch-spectrum}.
The best grid cell of anchored GD scores higher than that of anchored momentum by $1$ point, since most MAD sequences span few chunks, as discussed in Section~\ref{sec:discussion}~{\small\ding{182}}, while the advantage of momentum in Proposition~\ref{prop:momentum-advantage} arises across chunks.

The stability-aware $\lambda_{[k]}$ matches or exceeds the best $\lambda$ for momentum at every $C$, and is up to $1.1$ points below it for GD, losing up to $3.8$ points on Fuzzy ICR.
A possible cause is the running mean $\bar\lambda$ of Section~\ref{sec:derived-step}, which on the short and varied sequences of MAD is a poor estimate of the step of an individual chunk: on Fuzzy ICR, the clip in \eqref{eqn:mean-step} binds in more chunks than in language modeling at every $C$, up to $59.3\%$ at $C = 128$, against the values in Table~\ref{table:clip-binds}.
MAD scores specific capabilities on short sequences, so they need not follow the convergence of the internal optimizer: at $C = 16$ with the stability-aware $\lambda_{[k]}$, anchored GD scores above DeltaNet, whose online GD converges faster in the analysis, as shown in Table~\ref{table:mad-comparison-all}. We therefore use MAD for the dependence on $\lambda$ and $C$ and compare the optimizers in language modeling.

\subsection{Language modeling}
\label{sec:lm-pretraining}

To test the convergence landscapes of Figure~\ref{fig:anchored-gd-summary} in language modeling, we pretrain models of 370M parameters on 15B tokens of FineWeb-Edu, with the training recipe of Appendix~\ref{appendix:appendix-d}, with anchored GD and anchored momentum, each with and without the decay gate, over the same grid as on MAD.
We measure held-out perplexity on the last $1$B training tokens, in sequences of $4{,}096$ tokens, each scored before the model trains on it, and show it in Figure~\ref{fig:lm-landscape}.
We also evaluate perplexity on WikiText and LAMBADA~\cite{paperno2016lambadadatasetwordprediction}, and accuracy on LAMBADA, PIQA~\cite{bisk2019piqareasoningphysicalcommonsense}, HellaSwag~\cite{zellers2019hellaswagmachinereallyfinish}, WinoGrande~\cite{sakaguchi2019winograndeadversarialwinogradschema}, ARC-Easy and ARC-Challenge~\cite{clark2018thinksolvedquestionanswering}, and SIQA~\cite{sap2019socialiqacommonsensereasoningsocial}, given in Tables~\ref{table:derived-step} and~\ref{table:derived-step-mom}, and retrieval on the needle-in-a-haystack tasks of RULER~\cite{hsieh2024rulerwhatsrealcontext}, as detailed in Table~\ref{table:niah}.
For reference, we also pretrain Transformer++~\cite{touvron2023llamaopenefficientfoundation}, Mamba~\cite{gu2024mambalineartimesequencemodeling}, GLA~\cite{yang2024gatedlinearattentiontransformers}, DeltaNet~\cite{yang2025parallelizinglineartransformersdelta}, Mamba2~\cite{dao2024transformersssmsgeneralizedmodels} and Gated DeltaNet~\cite{yang2025gateddeltanetworksimproving} in the same setup.

As on MAD and consistent with the stability conditions of Propositions~\ref{prop:anch-gd-convergence} and~\ref{prop:anch-spectrum}, at each $C$ held-out perplexity improves with $\lambda$ up to the edge of the stable range. Unlike on MAD, this edge moves to smaller $\lambda$ as $C$ grows, and $\lambda = 1$ diverges in every family.

\begin{table}[t!]
  \caption{Language modeling evaluation of anchored GD without the decay gate, with the searched base learning rate $\lambda$ and the stability-aware $\lambda_{[k]}$ of Section~\ref{sec:derived-step}. Bold marks the best and underline the second-best value in each column within each chunk size. $\lambda = 1$ diverged at every chunk size and is omitted. The decay gate and momentum are in Tables~\ref{table:derived-step} and~\ref{table:derived-step-mom}.}
  \label{table:lm-gd-nogate}
  \begin{center}
    \begin{scriptsize}
        \setlength{\tabcolsep}{0.8pt}
        \begin{tabular}{@{}cl|cc|ccccccc|c@{}}
          \toprule
         & & \bfseries Wiki. & \bfseries LMB. & \bfseries LMB. & \bfseries PIQA & \bfseries Hella. & \bfseries Wino. & \bfseries ARC-e & \bfseries ARC-c & \bfseries SIQA & \\
         $C$ & $\lambda$ & ppl~$\downarrow$ & ppl~$\downarrow$ & acc~$\uparrow$ & acc~$\uparrow$ & acc\_n~$\uparrow$ & acc~$\uparrow$ & acc~$\uparrow$ & acc\_n~$\uparrow$ & acc~$\uparrow$ & \bfseries Avg. \\
          \midrule
          16 & $0.001$ & 39.36 & 149.26 & 16.88 & 62.95 & 32.69 & 50.36 & 50.08 & 23.81 & 36.08 & 38.98 \\
           & $0.01$ & 36.88 & 111.98 & 18.79 & \underline{63.71} & 33.41 & \underline{51.38} & 51.89 & 24.57 & \underline{37.21} & 40.14 \\
           & $0.1$ & \underline{33.07} & \underline{75.74} & \underline{22.18} & 63.60 & \underline{35.22} & 50.75 & \underline{54.04} & \underline{25.68} & \textbf{37.26} & \underline{41.25} \\
           & $\lambda_{[k]}$ & \textbf{32.54} & \textbf{64.17} & \textbf{24.18} & \textbf{64.47} & \textbf{35.76} & \textbf{52.33} & \textbf{54.38} & \textbf{26.37} & 37.10 & \textbf{42.08} \\
          \addlinespace
          32 & $0.001$ & 39.33 & 134.13 & 18.22 & 63.22 & 32.54 & \underline{49.72} & 51.43 & \underline{25.00} & 35.41 & 39.37 \\
           & $0.01$ & 37.18 & 112.81 & 19.06 & 63.71 & 33.50 & \textbf{50.67} & 52.36 & 23.98 & 36.95 & 40.03 \\
           & $0.1$ & \underline{33.43} & \underline{75.92} & \underline{21.73} & \textbf{64.74} & \underline{35.13} & 49.25 & \underline{52.69} & 24.66 & \textbf{37.36} & \underline{40.80} \\
           & $\lambda_{[k]}$ & \textbf{32.89} & \textbf{67.62} & \textbf{24.72} & \underline{64.42} & \textbf{35.57} & 48.62 & \textbf{54.67} & \textbf{25.34} & \underline{37.21} & \textbf{41.51} \\
          \addlinespace
          64 & $0.001$ & 39.81 & 139.21 & 17.43 & 62.73 & 32.68 & \underline{51.46} & 50.59 & \underline{24.66} & 35.98 & 39.36 \\
           & $0.01$ & 37.50 & 120.69 & 17.91 & 63.06 & 33.79 & \textbf{52.41} & 51.77 & 24.06 & \underline{36.69} & 39.96 \\
           & $0.1$ & \underline{33.93} & \underline{88.79} & \underline{20.43} & \textbf{64.09} & \underline{34.26} & 50.91 & \underline{52.19} & \underline{24.66} & \textbf{36.80} & \underline{40.48} \\
           & $\lambda_{[k]}$ & \textbf{33.86} & \textbf{87.63} & \textbf{21.41} & \underline{63.71} & \textbf{34.83} & 48.22 & \textbf{53.20} & \textbf{25.85} & 36.59 & \textbf{40.55} \\
          \addlinespace
          128 & $0.001$ & 39.83 & 136.87 & 17.81 & \underline{63.49} & 32.52 & \textbf{52.49} & \underline{50.46} & \textbf{25.60} & 35.11 & 39.64 \\
           & $0.01$ & \underline{38.02} & \underline{116.72} & \underline{18.57} & \textbf{64.31} & \underline{32.97} & 51.07 & \textbf{53.11} & 24.40 & \underline{35.26} & \underline{39.96} \\
           & $0.1$ & 55.46 & 260.91 & 14.38 & 60.34 & 29.39 & 48.70 & 46.21 & 23.46 & \underline{35.26} & 36.82 \\
           & $\lambda_{[k]}$ & \textbf{35.05} & \textbf{96.13} & \textbf{19.79} & \underline{63.49} & \textbf{34.24} & \underline{51.22} & 50.34 & \underline{24.91} & \textbf{37.21} & \textbf{40.17} \\
          \bottomrule
        \end{tabular}
    \end{scriptsize}
  \end{center}
\end{table}

\subsection{Pretraining with the stability-aware step}
\label{sec:derived-step-lm}

In each of the four families of Figure~\ref{fig:lm-landscape}, we also pretrain one model per $C$ in which $\lambda$ is replaced by the stability-aware step $\lambda_{[k]}$ of Section~\ref{sec:derived-step}.
Against the best $\lambda$ at each $C$, $\lambda_{[k]}$ gives the lowest held-out perplexity in 15 of the 16 settings and is $0.02$ above it in the remaining one, momentum with the decay gate at $C = 16$, as shown in Figure~\ref{fig:lm-landscape}.
Its WikiText and LAMBADA perplexities are the best or the second best in every setting, and its average accuracy is the best in 13 of the 16 settings, as shown in Table~\ref{table:lm-gd-nogate} for anchored GD without the decay gate and in Tables~\ref{table:derived-step} and~\ref{table:derived-step-mom} for all settings.

A fixed $\lambda$ that is best at small $C$ fails at large $C$. For GD, $\lambda = 0.1$ gives the lowest WikiText perplexity at $C \leq 64$, but at $C = 128$ it degrades sharply without the decay gate and falls behind the stability-aware $\lambda_{[k]}$ with it. For momentum, $\lambda = 0.1$ is best at $C = 16$ and diverges at $C \geq 32$.
The stability-aware step avoids this because it shrinks with $C$: without the gate, the median $\bar\lambda$ of GD is above $\lambda = 0.1$ at $C \leq 64$ and below it at $C = 128$, as shown in Table~\ref{table:derived-lambda}.

With the decay gate at $C = 16$, anchored momentum with the stability-aware $\lambda_{[k]}$ improves on Mamba, GLA and DeltaNet in both WikiText perplexity and average accuracy, and is behind Mamba2, Gated DeltaNet and Transformer++ in both, as shown in Table~\ref{table:pretrain-comparison-all}. Anchored GD with $\lambda_{[k]}$ improves on GLA and DeltaNet in both, and on Mamba in perplexity only.
On the needle-in-a-haystack tasks, anchored momentum lies between anchored GD and Gated DeltaNet at every context length, and its average is the highest after Gated DeltaNet, as shown in Table~\ref{table:niah}.

\section{Discussion}
\label{sec:discussion}

\noindent
{\small\ding{182}} \textbf{The stability landscape transfers from theory to practice.}
In language modeling and on MAD, the score improves with $\lambda$ up to the edge of the stable range, as in Figure~\ref{fig:anchored-gd-summary}. In language modeling, this edge moves to smaller $\lambda$ as $C$ grows, while on MAD the best $\lambda$ stays at $0.1$ for GD and $0.01$ for momentum at every $C$.
Most MAD configurations use sequences of $32$ to $128$ tokens, which span at most $8$ chunks at $C = 16$ and a single chunk at $C = 128$, so the error growth of Proposition~\ref{prop:anch-gd-convergence} compounds over few chunks.
In the momentum models with the decay gate, heads that take a larger step use less momentum, as the stability boundary in Figure~\ref{fig:anchored-gd-summary} suggests and Appendix~\ref{appendix:trained-analysis} details.

\noindent
{\small\ding{183}} \textbf{The stability condition can replace the search over the internal learning rate.}
The stability-aware $\lambda_{[k]}$ sets the learning rate of each chunk from its keys through the stability conditions and removes the search over $\lambda$, whose best fixed value changes with $C$, as shown in Section~\ref{sec:derived-step-lm}.
The bound of Proposition~\ref{prop:anch-gd-convergence}, the edge of the stable region in Figure~\ref{fig:anchored-gd-summary}, thus also sets the learning rate.

\noindent
{\small\ding{184}} \textbf{Anchored momentum lies between anchored GD and online GD.}
On the synthetic task, anchored momentum lies between anchored GD and online GD, as shown in Figure~\ref{fig:synthetic-curves}.
Language modeling follows the same order: at $C = 16$ with the stability-aware $\lambda_{[k]}$, anchored momentum lies between anchored GD and DeltaNet without the decay gate, and between anchored GD and Gated DeltaNet with it, as shown in Table~\ref{table:pretrain-comparison-all}, where DeltaNet takes the GD step \eqref{eqn:delta-update} at $C = 1$ and Gated DeltaNet takes it from the decayed state.
The held-out perplexity of momentum is lower than that of anchored GD at every $C$ and $\lambda$ at which both are stable, with and without the decay gate, as shown in Figure~\ref{fig:lm-landscape}.
Momentum diverges at smaller $\lambda$, as explained in Appendix~\ref{appendix:trained-analysis}.
Prior work adopts advanced internal optimizers on empirical grounds~\cite{behrouz2024titanslearningmemorizetest,behrouz2025atlaslearningoptimallymemorize,zhang2025testtimetrainingright}, while these results tie the quality of the model to the convergence of its internal optimizer: in language modeling, the better internal optimizer gives the better model across optimizers and their configurations.

\noindent
{\small\ding{185}} \textbf{The decay gate reduces the cost of larger chunks.}
From $C = 16$ to $C = 128$, the WikiText perplexity of both methods with $\lambda_{[k]}$ rises more than four times as much without the decay gate as with it, and the average accuracy falls by about $2$ points without the gate and barely changes with it, as shown in Tables~\ref{table:derived-step} and~\ref{table:derived-step-mom}.
The gate here follows Gated DeltaNet, as described in Appendix~\ref{appendix:chunkwise-gd}. A plain sigmoid gate, which decays faster in most heads, never diverged but lowered quality, as detailed in Appendix~\ref{appendix:trained-analysis}.

\noindent
{\small\ding{186}} \textbf{The keys are ill-conditioned, and their conditioning follows the memory horizon of each head.}
In every model with $\lambda_{[k]}$, the key covariance is ill-conditioned: its median $\kappa$ over heads exceeds $200$ and depends little on $C$, as shown in Table~\ref{table:key-kappa}.
The decay gate roughly doubles their effective rank and divides the median $\kappa$ by $4$ to $6$.

The gated heads with a half-life of their median gate above $100$ tokens concentrate their keys in few directions and have a median $\bar\lambda$ that falls with $C$, as all heads do without the gate, as detailed in Appendix~\ref{appendix:trained-analysis}.
The other heads, with a median half-life below $2$ tokens, are better conditioned, and since the gate weights all but the last few keys of a chunk close to zero, their $\bar\lambda$ stays nearly constant across $C$, as shown in Table~\ref{table:derived-lambda}.
Since they are most of the gated heads, this is consistent with the small cost of larger chunks in {\small\ding{185}}.

Adam and Muon precondition the gradient, which changes the effective $\kappa$.
If the preconditioner is constant within a chunk, it multiplies $\mathbf{H}$ in the error map of anchored GD, so the analysis and $\lambda_{[k]}$ apply to the transformed keys, as for DeltaNet in~\citet{tumma2026preconditioned}.
While $\lambda_{[k]}$ uses only the top eigenvalue of the keys of a chunk, the affine projection algorithm~\cite{ozeki1984adaptive} applies the inverse Gram matrix of the inputs of a block and so accounts for every direction.
Muon sets all singular values of the update to one, which removes $\lambda_{\max}$ from its scale and, applied once per chunk in LaCT~\cite{zhang2025testtimetrainingright}, also the growth with $C$ behind the bound of Proposition~\ref{prop:anch-gd-convergence}, consistent with the lower sensitivity to the step scale reported there. ATLAS~\cite{behrouz2025atlaslearningoptimallymemorize} applies Muon to the momentum of every token, so the update of a chunk still grows with $C$.

\section{Related work}

The design choices of linear recurrent models are often backed only by empirical performance, while we derive the configuration from the convergence of the internal optimizer.
TTT~\cite{sun2025learninglearntesttime} frames the recurrent state update as online gradient descent, Titans~\cite{behrouz2024titanslearningmemorizetest} and ATLAS~\cite{behrouz2025atlaslearningoptimallymemorize} extend it to momentum and Muon, and LaCT~\cite{zhang2025testtimetrainingright} applies Muon to large chunks.
Momentum DeltaNet~\cite{huang2026mdn} applies momentum at every token with an exact chunkwise algorithm, and its gains over Gated DeltaNet match those of anchored momentum over anchored GD.

TTT layers with an inner-product loss reduce to linear attention~\cite{liu2026ttt}, while under the regression loss the update \eqref{eqn:delta-update} adds the term $\theta_t S_{t-1} k_t k_t^\top$, in which the step multiplies the state and cannot be absorbed into the values.
A strong decay gate makes this term small, so the reduction holds approximately for the plain sigmoid gate of Section~\ref{sec:discussion}~{\small\ding{185}}, but not for the heads with a long memory under the gate of Gated DeltaNet in Section~\ref{sec:discussion}~{\small\ding{186}}.

Longhorn~\cite{liu2024longhornstatespacemodels} derives a recurrent state update from online learning, with a step normalized by $\|k_t\|^2$, as in normalized LMS~\cite{nagumo1967learning}. The stability-aware step normalizes it by $\lambda_{\max}$ of the keys of a chunk, its counterpart under anchoring.
Transformers implicitly implement optimization algorithms in their forward pass~\cite{vonoswald2024uncoveringmesaoptimizationalgorithmstransformers}.
These works and the test-time regression view of Section~\ref{sec:ttr-perspective} establish the \emph{existence} of an optimization interpretation, from which we derive \emph{quantitative} convergence guarantees and design rules.

\section{Conclusion}

We presented a convergence analysis of the anchored optimizers behind TTT layers, whose stability and convergence landscapes carry over to downstream performance on synthetic tasks and language modeling.
Applied per chunk, the same stability conditions give the stability-aware step, an internal learning rate that matches or outperforms grid search in language modeling for both optimizers, with and without the decay gate.

This work establishes a methodology for principled design of TTT-like architectures: derive the stability and convergence properties of the internal optimizer and set the internal learning rate from them.
As more models adopt the test-time optimization perspective~\cite{behrouz2024titanslearningmemorizetest,behrouz2025itsconnectedjourneytesttime,behrouz2025atlaslearningoptimallymemorize,behrouz2025nestedlearningillusiondeep}, extending this analysis to preconditioned optimizers such as Adam~\cite{kingma2017adammethodstochasticoptimization} and Muon~\cite{jordan2024muon} is a natural next step.

\ificmlshowauthors
\section*{Acknowledgements}
We acknowledge EuroHPC JU for awarding the project ID EHPC-AI-2024A01-059 access to Karolina at IT4Innovations, Czech Republic, the project ID EHPC-DEV-2025D10-082 access to Leonardo at CINECA, Italy, and the project ID EHPC-AIF-2026SC03-073 access to JUPITER at the J\"ulich Supercomputing Centre, Germany.
We thank the Webis Group for supporting our experiments.
\fi

\section*{AI Use Statement}

The authors used Claude Code (Anthropic) to search the literature, to check the proofs, to implement parts of the model code, to write and debug the scripts that measure the trained models and plot the figures, to revise and shorten the manuscript, including drafting reformulated sentences, and to port the paper to the conference template.
The research ideas, the theoretical results and the experimental design are the authors' own.
All AI-assisted outputs, including text, code, proof checks and citations, were reviewed and verified by the authors, who take full responsibility for the paper.

\section*{Impact Statement}
This paper presents work whose goal is to advance the field of Machine
Learning. There are many potential societal consequences of our work, none
which we feel must be specifically highlighted here.

\bibliography{bibliography}
\bibliographystyle{icml2027}

\newpage
\appendix
\onecolumn

\section{Proofs of propositions in Section~\ref{sec:analysis}}
\label{appendix:appendix-a}

\begin{proposition}
  \label{prop:expected-loss}
  The expected gradient of the loss in equation \eqref{eqn:theoretical-loss} w.r.t.\ $m$ is:
    \begin{equation}
        \nabla_m \mathcal{L}(m) = \mathbf{H}{\Delta m},
    \end{equation}
    where $\Delta m = m - m^\star$.
\end{proposition}
\begin{proof}
Substituting $y_t = {m^\star}^\top x_t + \varepsilon_t$ and defining $\Delta m = m - m^\star$:
\begin{align}
\ell{\left(m; x_t, y_t\right)} &= \frac{1}{2}\left(\Delta m^\top x_t - \varepsilon_t\right)^2 \notag \\    &= \frac{1}{2}\left(\Delta m^\top x_t\right)^2        - \Delta m^\top x_t \varepsilon_t        + \frac{1}{2}\varepsilon_t^2 \notag \\    &= \frac{1}{2}\Delta m^\top x_t x_t^\top \Delta m - \Delta m^\top x_t \varepsilon_t        + \frac{1}{2}\varepsilon_t^2.
\end{align}
The population loss is defined as:
\begin{equation}
\mathcal{L}{\left(m\right)} = \mathbb{E}_{x_t, \varepsilon_t}{\left[
\ell{\left(m; x_t, y_t\right)}\right]} = \frac{1}{2}\Delta m^\top \mathbf{H} \Delta m + \frac{1}{2}\mathrm{Var}\left( \varepsilon \right),
\end{equation}
Taking the derivative w.r.t. $m$:
\[
    \nabla_m\mathcal{L}(m) = \mathbf{H}{\Delta m}.
\]
\end{proof}

\begin{proof}[Proof of Proposition~\ref{prop:anch-gd-convergence}]
Within a chunk of length $C$, anchored gradient descent evaluates all gradients at the anchor $m^{(k)}$ and performs $C$ within-chunk parameter updates using gradients evaluated at the chunk anchor, which is equivalent to a single macro update at the chunk boundary:
\begin{equation}
    m^{(k+1)} = m^{(k)} - \theta \sum_{i=1}^{C} \nabla_m \ell\left(m^{(k)}; x_{i}^{(k)}, y_{i}^{(k)}\right).
\end{equation}
Using Proposition~\ref{prop:expected-loss}, we have the following chunk-to-chunk dynamics:
\begin{equation}
    m^{(k+1)} \underset{\mathbb{E}_{x, \varepsilon}}{=} m^{(k)} - \theta C \, \mathbf{H}\left(m^{(k)} - m^\star\right).
\end{equation}
The effective step size is $\gamma^{\mathrm{(anch)}}_{\mathrm{GD}} = \theta C$. Consider a direction of $\mathbf{H}$ corresponding to eigenvalue $\lambda\in[\lambda_{\min},\lambda_{\max}]$, and let $e^{(k)} = m^{(k)} - m^\star$. The corresponding error recursion is:
\begin{equation}
 e^{(k+1)} = (1-\gamma^{\mathrm{(anch)}}_{\mathrm{GD}}\lambda)e^{(k)},
\end{equation}
and the worst-case per-chunk convergence rate over the spectrum is:
\begin{equation}
\rho^{\mathrm{(anch)}}_{\mathrm{GD}}
= \max_{\lambda\in[\lambda_{\min},\lambda_{\max}]} \big| 1 -\gamma^{\mathrm{(anch)}}_{\mathrm{GD}}\lambda \big| .
\end{equation}
Since $\gamma^{\mathrm{(anch)}}_{\mathrm{GD}}\lambda > 0$, $|1 - \gamma^{\mathrm{(anch)}}_{\mathrm{GD}}\lambda| < 1$ if and only if $\gamma^{\mathrm{(anch)}}_{\mathrm{GD}}\lambda < 2$, so $\rho^{\mathrm{(anch)}}_{\mathrm{GD}} < 1$ if and only if $\theta C \lambda_{\max} < 2$.
The rate $\rho^{\mathrm{(anch)}}_{\mathrm{GD}}$ is minimized by:
\begin{equation}
\gamma^{\mathrm{(anch)}}_{\mathrm{GD}}
= \frac{2}{\lambda_{\min}+\lambda_{\max}},
\end{equation}
With $\kappa$ defined as the condition number of $\mathbf{H}$, this yields the optimal convergence rate:
\begin{equation}
\rho^{\mathrm{(anch)}}_{\mathrm{GD}}
= \frac{\lambda_{\max}-\lambda_{\min}}{\lambda_{\max}+\lambda_{\min}}
= \frac{\kappa-1}{\kappa+1} = 1 - \frac{2}{\kappa+1}.
\end{equation}
After $K$ \emph{chunks}, the squared error satisfies
\begin{equation}
    \|m^{(K)}-m^\star\|^2
    \underset{\mathbb{E}_{x, \varepsilon}}{\le} (\rho^{\text{(anch)}}_{\text{GD}})^{2K}\|m^{(0)}-m^\star\|^2.
\end{equation}
Using the inequality $1-x\le e^{-x}$ with
$x=2/(\kappa+1)$, we obtain the bound
\begin{equation}
    (\rho^{\text{(anch)}}_{\text{GD}})^{2K}
    \le \exp\!\left(-\frac{4K}{\kappa+1}\right).
    \label{eqn:rho-boundary}
\end{equation}
Setting the bound equal to $\epsilon$ and solving for the number of chunks $K$:
\begin{equation}
\exp\!\left(-\frac{4K}{\kappa+1}\right) \le \epsilon \quad\Longrightarrow\quad K \ge \frac{\kappa+1}{4}\log\frac{1}{\epsilon}.
\label{eqn:k-boundary}
\end{equation}
Thus, for the relative squared error to be at most $\epsilon$, it suffices to take $N^{\text{(anch)}}_{\text{GD}}$ \emph{steps}:
\begin{equation}
N^{\text{(anch)}}_{\text{GD}}
= \frac{C \left(\kappa + 1 \right)}{4}\log\frac{1}{\epsilon} = O{\left( \kappa \right)}.
\end{equation}
\end{proof}

\begin{proof}[Proof of Proposition~\ref{prop:anch-spectrum}]
Applying Proposition~\ref{prop:expected-loss} to equations \eqref{eqn:momentum-s}--\eqref{eqn:momentum-equations}, we have the following chunk-to-chunk dynamics:
\begin{equation}
m^{(k+1)} \underset{\mathbb{E}_{x, \varepsilon}}{=} m^{(k)} + \nu s^{(k)} - \gamma^{\mathrm{(anch)}}_{\mathrm{mom}} \mathbf{H}\left(m^{(k)} - m^\star\right),
\label{eqn:momentum-update}
\end{equation}
where $\nu = \eta\frac{1 - \eta^C}{1 - \eta}$ and the effective step size $\gamma^{\mathrm{(anch)}}_{\mathrm{mom}}$ is
\begin{equation}
\gamma^{\mathrm{(anch)}}_{\mathrm{mom}} =  \theta\frac{ C - \nu}{1 - \eta}.
\label{eqn:mom-gamma}
\end{equation}
Therefore, the chunk-to-chunk transition matrix along an eigenvector of $\mathbf{H}$ with the eigenvalue $\lambda$ is:
\begin{align}
A^{\mathrm{(anch)}}_{\mathrm{mom}}(\lambda)
&=
\begin{pmatrix}
1 - \gamma^{\mathrm{(anch)}}_{\mathrm{mom}}\lambda & \nu \\[4pt]
-\theta\frac{\nu}{\eta}\lambda & \eta^C
\end{pmatrix}.
\end{align}
The per-chunk convergence rate $\rho{\left( \lambda \right)}$ is governed by the spectral radius of matrix $A^{\mathrm{(anch)}}_{\mathrm{mom}}(\lambda)$ for the eigenvalue $\lambda$ corresponding to the eigenvector of $\mathbf{H}$ with the slowest convergence:
\begin{equation}
    \rho^{\mathrm{(anch)}}_{\mathrm{mom}}=\max_{\lambda\in[\lambda_{\min},\lambda_{\max}]}\rho(\lambda).
    \label{eqn:mom-spectrum-max}
\end{equation}
Let $\tau(\lambda)$ and $\delta(\lambda)$ denote the trace and determinant of
$A^{\mathrm{(anch)}}_{\mathrm{mom}}(\lambda)$:
\begin{align}
\tau(\lambda)&=1-\gamma^{\mathrm{(anch)}}_{\mathrm{mom}}\lambda+\eta^C, \\
\delta(\lambda)&=\eta^C + d_C(\eta,\theta)\lambda,
\end{align}
where:
\begin{equation}
    d_C(\eta,\theta) = \frac{\theta\nu^2}{\eta} - \gamma^{\text{(anch)}}_{\text{mom}}\eta^C
= \frac{\theta\,(\nu - C\eta^C)}{1-\eta}.
\label{eqn:dc-closed}
\end{equation}
For $C \ge 2$ this is strictly positive: $\nu - C\eta^C = \sum_{k=1}^{C}(\eta^k-\eta^C)>0$,
since every term with $k<C$ is positive.

The eigenvalues of $A^{\mathrm{(anch)}}_{\mathrm{mom}}(\lambda)$ lie inside the unit disk if and only if
\begin{equation}
|\delta(\lambda)| < 1,
\qquad
1 - \tau(\lambda) + \delta(\lambda) > 0,
\qquad
1 + \tau(\lambda) + \delta(\lambda) > 0.
\label{eqn:jury}
\end{equation}
The first condition $|\delta(\lambda_{\max})|<1$ requires
\begin{equation}
\eta^C + d_C\lambda_{\max}
= \eta^C + \frac{\theta(\nu - C\eta^C)}{1-\eta}\,\lambda_{\max} < 1,
\label{eqn:jury-first}
\end{equation}
the second condition is
\begin{equation}
1-\tau(\lambda)+\delta(\lambda)
= (\gamma^{\mathrm{(anch)}}_{\mathrm{mom}}+d_C)\lambda
= \frac{\theta\,C\,(1-\eta^C)}{1-\eta}\,\lambda > 0,
\label{eqn:mom-identity}
\end{equation}
and the third, combined with~\eqref{eqn:jury-first}, gives
\begin{equation}
\gamma^{\mathrm{(anch)}}_{\mathrm{mom}}\lambda_{\max}
< 2(1+\eta^C)+d_C\lambda_{\max} < 3+\eta^C \le 4.
\label{eqn:jury-third}
\end{equation}

Writing the eigenvalues of $A^{\mathrm{(anch)}}_{\mathrm{mom}}(\lambda)$ as $\mu_1,\mu_2$ and $w_i=1-\mu_i$, the characteristic polynomial gives, for every $\lambda$,
\begin{equation}
w_1w_2 = 1-\tau(\lambda)+\delta(\lambda)
= (\gamma^{\mathrm{(anch)}}_{\mathrm{mom}}+d_C)\lambda,
\qquad
w_1+w_2 = 2-\tau(\lambda) = (1-\eta^C)+\gamma^{\mathrm{(anch)}}_{\mathrm{mom}}\lambda.
\label{eqn:w-identities}
\end{equation}

Set $\theta = \frac{2(1-\eta)}{C\lambda_{\max}}$.
Substituting $\theta$ into \eqref{eqn:mom-gamma} and \eqref{eqn:dc-closed} gives
\begin{equation}
\gamma^{\mathrm{(anch)}}_{\mathrm{mom}}\lambda_{\max}=\frac{2(C-\nu)}{C},
\qquad
d_C\lambda_{\max}=\frac{2(\nu-C\eta^C)}{C}.
\label{eqn:theta-star-subs}
\end{equation}
We check the stability conditions \eqref{eqn:jury}.
First, by \eqref{eqn:theta-star-subs} and the convexity bound $\nu\le C(\eta+\eta^C)/2$,
\begin{equation}
\delta(\lambda_{\max})=\eta^C+d_C\lambda_{\max}=\frac{2\nu}{C}-\eta^C \le \eta < 1;
\label{eqn:delta-max}
\end{equation}
since $d_C>0$, $\delta(\lambda)$ is positive and increasing in $\lambda$.
Second, $1-\tau+\delta>0$ is \eqref{eqn:mom-identity}.
Third, $1+\tau(\lambda)+\delta(\lambda)=2+2\eta^C-(\gamma^{\mathrm{(anch)}}_{\mathrm{mom}}-d_C)\lambda$
is affine in $\lambda$, so it is positive on the spectrum once it is positive
at both endpoints: at $\lambda_{\max}$, substituting \eqref{eqn:theta-star-subs},
\begin{equation}
1+\tau(\lambda_{\max})+\delta(\lambda_{\max})
= 2+2\eta^C-\frac{2(C-\nu)}{C}+\frac{2(\nu-C\eta^C)}{C}
= \frac{4\nu}{C}>0,
\label{eqn:pm1-max}
\end{equation}
and at $\lambda_{\min}$, using $\gamma^{\mathrm{(anch)}}_{\mathrm{mom}}\lambda_{\min}
\le(\gamma^{\mathrm{(anch)}}_{\mathrm{mom}}+d_C)\lambda_{\min}=\frac{2(1-\eta^C)}{\kappa}
\le 2(1-\eta^C)$,
\begin{equation}
1+\tau(\lambda_{\min})+\delta(\lambda_{\min})
= 2 + 2\eta^C + d_C\lambda_{\min} -\gamma^{\mathrm{(anch)}}_{\mathrm{mom}}\lambda_{\min}
\ge 4\eta^C + d_C\lambda_{\min} > 4\eta^C > 0.
\label{eqn:pm1-min}
\end{equation}
Hence $(\theta,\eta)$ is stable.
Defining $P = w_1 w_2\big|_{\lambda_{\min}}, S = w_1 + w_2\big|_{\lambda_{\min}}$
and using \eqref{eqn:w-identities} and \eqref{eqn:theta-star-subs}
\begin{equation}
P = \frac{2(1-\eta^C)}{\kappa},
\qquad
1-\eta^C \;\le\; S \;\le\; (1-\eta^C)\Big(1+\frac{2}{\kappa}\Big),
\label{eqn:w-at-lmin}
\end{equation}
where the upper bound uses
$\gamma^{\mathrm{(anch)}}_{\mathrm{mom}}\lambda_{\min}\le P$.
Consequently, for $\kappa$ sufficiently large,
$\tau^2-4\delta=S^2-4P\ge(1-\eta^C)^2-\tfrac{8(1-\eta^C)}{\kappa}>0$
and $\tau(\lambda_{\min})=1+\eta^C-\gamma^{\mathrm{(anch)}}_{\mathrm{mom}}\lambda_{\min}>0$,
so both roots at $\lambda_{\min}$ are real and positive.
The smaller of $w_1,w_2$ is
\begin{equation}
w_{\min}
=\frac{S-\sqrt{S^2-4P}}{2}
=\frac{P}{S}
+O\!\left(\frac{P^2}{S^3}\right)
=\frac{2}{\kappa}+O\!\left(\frac{1}{\kappa^2}\right),
\label{eqn:wmin-exact}
\end{equation}
where the middle step expands $\sqrt{1-4P/S^2}$ to first order,
valid since $P/S^2=O(1/\kappa)$ by \eqref{eqn:w-at-lmin}.
Hence $\rho(\lambda_{\min})=1-w_{\min}=1-\frac{2}{\kappa}+O(1/\kappa^2)$.
Since $\delta(\lambda)>0$, real roots share a sign, which leaves three cases.
For real positive roots, $w_{\min}\ge \frac{w_1 w_2}{w_1 + w_2}$, which by \eqref{eqn:w-identities} is nondecreasing in $\lambda$, hence $w_{\min}\ge \frac{P}{S}$ and $\rho(\lambda)\le 1-\frac{P}{S}$.
For complex roots, $\rho(\lambda)=\sqrt{\delta(\lambda)}\le\sqrt{\delta(\lambda_{\max})}\le\sqrt{\eta}$ by \eqref{eqn:delta-max}.
For real negative roots, $(1+\mu_1)(1+\mu_2)=1+\tau(\lambda)+\delta(\lambda)\ge\min\!\left(\frac{4\nu}{C},\,4\eta^C\right)$ by \eqref{eqn:pm1-max}--\eqref{eqn:pm1-min} and affineness, and $1+\mu_i\le2$ gives $\rho(\lambda)\le 1-\frac12\min\!\left(\frac{4\nu}{C},\,4\eta^C\right)$.
The latter two bounds are constants strictly below $1$, hence each branch obeys $\rho(\lambda)\le\rho(\lambda_{\min})+O(1/\kappa^2)$ for $\kappa$ large, so
\begin{equation}
\rho^{\mathrm{(anch)}}_{\mathrm{mom}} = 1-\frac{2}{\kappa}+O\!\left(\frac{1}{\kappa^2}\right),
\label{eqn:mom-rate-achieved}
\end{equation}
and $N^{\mathrm{(anch)}}_{\mathrm{mom}}=O(\kappa)$ follows as in \eqref{eqn:rho-boundary}--\eqref{eqn:k-boundary}.

This rate cannot be substantially improved by any stable $(\theta,\eta)$.
Define the rate coefficient
\begin{equation}
r := \frac{\theta C\lambda_{\min}}{1-\eta}
= \frac{(\gamma^{\mathrm{(anch)}}_{\mathrm{mom}}+d_C)\lambda_{\min}}{1-\eta^C}.
\label{eqn:r-def}
\end{equation}
Since $\eta^k$ is convex,
$1-\eta^k$ is concave in $k$, so
\begin{equation}
1-\eta^k \ge \frac{k}{C}(1-\eta^C) \quad\text{for all } 1\le k\le C.
\label{eqn:concavity}
\end{equation}

\emph{Case $\eta^C\le \tfrac12$.}
From~\eqref{eqn:concavity},
$C-\nu=\sum_{k=1}^C(1-\eta^k)\ge \frac{1-\eta^C}{C}\sum_{k=1}^C k = \frac{(C+1)(1-\eta^C)}{2}\ge \frac{C+1}{4}$.
Then~\eqref{eqn:jury-third} gives
$\frac{\theta}{1-\eta}=\frac{\gamma^{\mathrm{(anch)}}_{\mathrm{mom}}}{C-\nu}\le \frac{16}{(C+1)\lambda_{\max}}$,
so $r\le \frac{16C}{(C+1)\kappa} \le \frac{16}{\kappa}$.

\emph{Case $\eta^C\ge \tfrac12$.}
Write $\nu-C\eta^C=\sum_{k=1}^{C-1}\eta^k(1-\eta^{C-k})$.
Each factor satisfies $\eta^k\ge\eta^C\ge\tfrac12$ and, by~\eqref{eqn:concavity} applied at index $C-k$,
$1-\eta^{C-k}\ge \frac{C-k}{C}(1-\eta^C)$.
Hence $\nu-C\eta^C \ge \frac{1-\eta^C}{2C}\sum_{k=1}^{C-1}(C-k) = \frac{(C-1)(1-\eta^C)}{4}$.
Substituting into~\eqref{eqn:jury-first}:
$r\le \frac{C(1-\eta^C)}{(\nu-C\eta^C)\kappa}\le \frac{4C}{(C-1)\kappa}\le \frac{8}{\kappa}$
for $C\ge2$.

\noindent In both cases, stability requires $r\le 16/\kappa$ when $C\ge 2$.
At $\lambda_{\min}$, the identities \eqref{eqn:w-identities} read $w_1w_2=r(1-\eta^C)$ and $w_1+w_2\ge 1-\eta^C$.
For real roots, $\mu_i\in(-1,1)$, so $w_i\in(0,2)$. Then $w_{\max}\ge(w_1+w_2)/2\ge(1-\eta^C)/2$, hence $w_{\min}=w_1w_2/w_{\max}\le 2r$, and, writing $\mu_{\max}$ for the larger root,
$\rho(\lambda_{\min})=\max_i|\mu_i|\ge\mu_{\max}=1-w_{\min}\ge1-2r$.
For complex roots, $(w_1+w_2)^2<4w_1w_2$ forces $1-\eta^C<4r$, and
$\rho(\lambda_{\min})=\sqrt{\delta(\lambda_{\min})}\ge\sqrt{\eta^C}\ge\eta^C>1-4r$.
Either way,
\begin{equation}
\rho^{\mathrm{(anch)}}_{\mathrm{mom}}\ge\rho(\lambda_{\min})\ge 1-4r\ge 1-\frac{64}{\kappa},
\label{eqn:mom-lower}
\end{equation}
so no stable configuration attains a per-chunk rate faster than $1-64/\kappa$.
\end{proof}

\begin{proof}[Proof of Proposition~\ref{prop:momentum-advantage}]
Set $\theta=\frac{2(1-\eta)}{C\lambda_{\max}} + \varepsilon$ for $\varepsilon>0$.
At $\varepsilon=0$, all three stability conditions \eqref{eqn:jury} hold with strict margins, by \eqref{eqn:delta-max}, \eqref{eqn:mom-identity} and \eqref{eqn:pm1-max}--\eqref{eqn:pm1-min}, and are continuous in $\theta$, so stability persists for all sufficiently small $\varepsilon>0$.

By~\eqref{eqn:mom-identity}, at $\lambda_{\min}$,
\begin{equation}
w_1w_2 = \frac{\theta C\lambda_{\min}}{1-\eta}(1-\eta^C)
= \left(\frac{2}{\kappa}+\frac{\varepsilon C\lambda_{\min}}{1-\eta}\right)(1-\eta^C),
\end{equation}
where $\frac{\varepsilon C\lambda_{\min}}{1-\eta}=O(1/\kappa)$ since $\lambda_{\min}=\lambda_{\max}/\kappa$, so \eqref{eqn:wmin-exact} applies and
\begin{equation}
\rho(\lambda_{\min}) = 1-w_{\min}
= 1 - \frac{2}{\kappa} - \frac{\varepsilon C}{1-\eta}\,\lambda_{\min}
+ O{\left(\frac{1}{\kappa^2}\right)}.
\end{equation}
The three branch bounds in the proof of Proposition~\ref{prop:anch-spectrum} are continuous in $\theta$, so for $\varepsilon$ small the maximum in \eqref{eqn:mom-spectrum-max} is again attained at $\lambda_{\min}$ up to $O(1/\kappa^2)$:
\begin{equation}
\rho^{\text{(anch)}}_{\text{mom}}
= 1 - \frac{2}{\kappa} - \frac{\varepsilon C}{1-\eta}\,\lambda_{\min}
+ O{\left(\frac{1}{\kappa^2}\right)},
\end{equation}
hence
\begin{equation}
\rho^{\text{(anch)}}_{\text{mom}} - \rho^{\text{(anch)}}_{\text{GD}} = \frac{2}{\kappa+1} - \frac{2}{\kappa} - \frac{\varepsilon C}{1-\eta}\,\lambda_{\min} + O{\left(\frac{1}{\kappa^2}\right)} = -\frac{\varepsilon C}{1-\eta}\,\lambda_{\min} + O{\left(\frac{1}{\kappa^2}\right)} < 0
\end{equation}
for $\kappa$ sufficiently large.
\end{proof}

\section{Synthetic task}
\label{appendix:appendix-b}
In the synthetic data experiments, each sequence is generated from a linear dynamical system with state $x_t \in \mathbb{R}^d$:
\begin{equation}
x_{t+1} = W^\star x_t,
\label{eqn:synthetic-transition}
\end{equation}
where $W^\star \in \mathbb{R}^{d \times d}$ is a random orthogonal transition matrix, drawn for each sequence.
Unlike~\citet{vonoswald2024uncoveringmesaoptimizationalgorithmstransformers}, the sequences have no noise.
The goal is to reconstruct the transition matrix $W^\star$ with an online gradient descent method by optimizing a quadratic objective:
\begin{equation}
    \mathcal{L}{\left( W \right)} = \frac{1}{2}\Vert W x_t - x_{t + 1}\Vert_2^2
\end{equation}
This corresponds to finding an optimal hidden state matrix in a test-time optimization scenario when the key-value association is fixed over time.
To create a controlled ill-conditioned setting analogous to the theoretical analysis, we introduce anisotropy by scaling each observation $x_t$:
\begin{equation}
\tilde x_t = A x_t,
\end{equation}
where $A = \operatorname{diag}(a_1, \dots, a_d)$ is a diagonal matrix with log-spaced entries from $1$ to $\sqrt{\kappa}$, which allows us to control the condition number by changing the values of $\kappa$. Inputs and targets are both scaled, so the internal model recovers $A W^\star A^{-1}$. Each sequence is then scaled so that the top eigenvalue of its input covariance is $0.25$, the $\lambda_{\max}$ of the analytical rates in Figure~\ref{fig:anchored-gd-summary}, which makes step size choices scale-invariant. Unless stated otherwise, all experiments use dimensionality $d = 32$.

\paragraph{Experimental setup.}
Figures~\ref{fig:synthetic-curves} and~\ref{fig:synthetic-oscillations} use batches of $128$ sequences and Figure~\ref{fig:anchored-gd-summary} batches of $1{,}024$ sequences, each of $2{,}048$ tokens and with a single random seed.
In Figure~\ref{fig:anchored-gd-summary}, each sequence is cut to a whole number of chunks, a configuration diverges when its final loss exceeds that of the zero state for at least $10\%$ of the sequences, and the color shows the median over the sequences of the loss over the last $256$ tokens.
In Figures~\ref{fig:synthetic-curves} and~\ref{fig:synthetic-oscillations}, lines show the geometric mean over the sequences, and shaded bands show $\pm 0.4$ standard deviations of the log loss in Figure~\ref{fig:synthetic-curves} and $\pm 1$ in Figure~\ref{fig:synthetic-oscillations}.
The hyperparameters of Figure~\ref{fig:synthetic-curves} minimize the mean loss over the last $256$ tokens.

\begin{figure}[h!]
  \centering
  \begin{tabular}{@{}c@{\hspace{0.1in}}c@{}}
    {\small $d = 2$} & {\small $d = 8$} \\
    \includegraphics[width=3.3in]{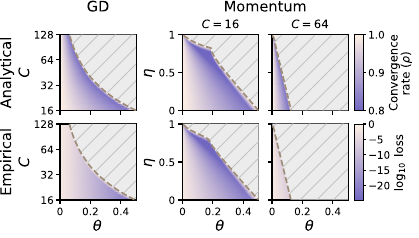} & \includegraphics[width=3.3in]{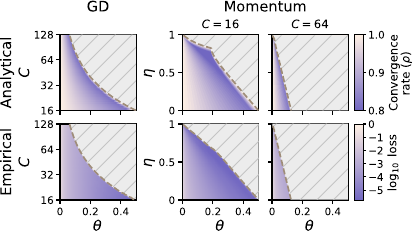} \\[0.5em]
    {\small $d = 64$} & {\small $d = 128$} \\
    \includegraphics[width=3.3in]{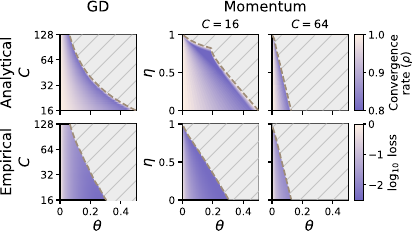} & \includegraphics[width=3.3in]{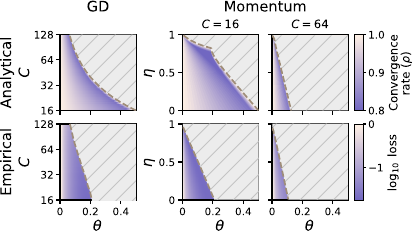}
  \end{tabular}
  \caption{Figure~\ref{fig:anchored-gd-summary} for inputs of dimension $d \in \{2, 8, 64, 128\}$. The color scale of the empirical loss is set separately for each $d$, since smaller $d$ reaches lower losses.}
  \label{fig:synthetic-dims}
\end{figure}

\paragraph{Condition number and dimension.}
Figure~\ref{fig:synthetic-curves} uses $\kappa = 1{,}000$, so that the gap between the $O{\left( \sqrt{\kappa} \right)}$ of classical momentum and the $O{\left( \kappa \right)}$ of gradient descent shows in the loss curves, and Figure~\ref{fig:synthetic-oscillations} uses the same sequences.
Figure~\ref{fig:anchored-gd-summary} uses $\kappa = 10$, which keeps training stable over a wide range of $\theta$ and makes the boundary of the stable region visible without reaching the limits of numerical precision. Its analytical rates use eigenvalues in $[0.025, 0.25]$, the spectrum of the synthetic inputs.
Figure~\ref{fig:synthetic-dims} repeats Figure~\ref{fig:anchored-gd-summary} for $d \in \{2, 8, 64, 128\}$. At the same $\kappa$, $\operatorname{tr}\mathbf{H}/\lambda_{\max}$ grows with $d$, so for larger $d$ the empirical boundary of anchored GD departs from the analytical one at larger $C$.

\section{Model architecture and algorithm description}
\label{appendix:appendix-c}

\subsection{Model architecture}

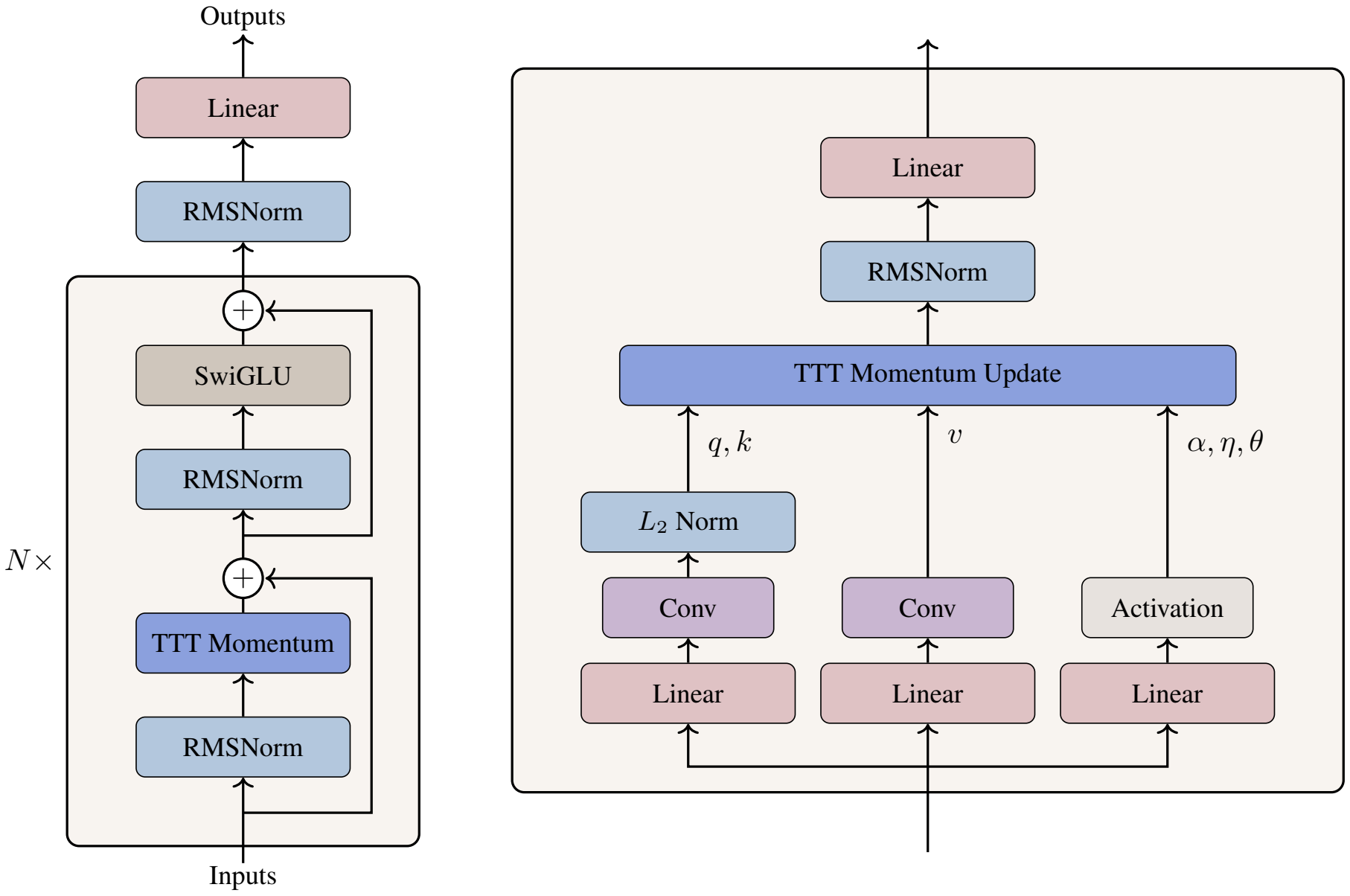
\begin{figure}[H]
  \begin{center}
  \resizebox{0.7\textwidth}{!}{%
  \begin{tikzpicture}[node distance=6mm]

\node[textnode] (in) {Inputs};

\node[norm, above=1cm of in] (ln1) {RMSNorm};
\node[deltanet, above=5mm of ln1] (dn) {TTT Momentum};

\node[norm, above=1.2cm of dn] (ln2) {RMSNorm};
\node[swiglu, above=5mm of ln2] (sg) {SwiGLU};

\node[norm, above=1.2cm of sg] (ln3) {RMSNorm};
\node[linear, above=5mm of ln3] (lin_out) {Linear};

\node[textnode, above=5mm of lin_out] (out) {Outputs};

\coordinate (mid_in_ln1) at ($(in)!0.5!(ln1)$);
\coordinate (mid_dn_ln2) at ($(dn)!0.5!(ln2)$);
\coordinate (mid_sg_ln3) at ($(sg)!0.5!(ln3)$);

\draw[arrow] (in) -- (ln1);
\draw[arrow] (ln1) -- (dn);
\draw[arrow]
    (dn) -- (ln2)
    node[midway, circle, draw, inner sep=1pt, fill=white, yshift=-2mm] {$+$};
\draw[arrow] (ln2) -- (sg);
\draw[arrow]
    (sg) -- (ln3)
    node[midway, circle, draw, inner sep=1pt, fill=white, yshift=-2mm] {$+$};
\draw[arrow] (ln3) -- (lin_out);
\draw[arrow] (lin_out) -- (out);

\draw[arrow]
  (mid_in_ln1)
    -- ++(15mm,0)
    |- ($(mid_dn_ln2)+(2.6mm,-2mm)$);

\draw[arrow]
  ($(mid_dn_ln2)+(0,3mm)$)
    -- ++(15mm,0)
    |- ($(mid_sg_ln3)+(2.6mm,-2mm)$);
\begin{pgfonlayer}{background}
\node[
  draw,
  rounded corners,
  thick,
  fit=(ln1)(dn)(ln2)(sg),
  inner sep=8mm,
  fill=background!20,
  label=left:$N \times$
] (leftblock) {};
\end{pgfonlayer}

\node[deltanet,
  right=8cm of sg.center,
  anchor=center,
  minimum width=7.2cm
] (delta) {TTT Momentum Update};

\coordinate (inputs) at ($(delta.south)+(0,-12mm)$);
\coordinate (row_conv)  at ($(delta.south)+(0,-20mm)$);
\coordinate (row_linear) at ($(row_conv)+(0,-10mm)$);

\def\xleft{-2.8cm}
\def\xmid{0cm}
\def\xright{2.8cm}

\node[norm, above=5mm of delta] (lnr) {RMSNorm};
\node[linear, above=5mm of lnr] (linr) {Linear};

\node[norm, anchor=north] (l2) at ($(delta.south)+(\xleft,-10mm)$) {$L_2$ Norm};
\node[conv, anchor=north] (conv_q) at ($(row_conv)+(\xleft,0)$) {Conv};
\node[linear, anchor=north] (lin_q) at ($(row_linear)+(\xleft,0)$) {Linear};

\draw[arrow]
  (l2.north) -- ($(delta.south)+(\xleft,0)$)
  node[
    pos=1,
    anchor=north west,
    xshift=1mm,
    yshift=-1.5mm
  ] {$q,k$};

\node[conv, anchor=north] (conv_v) at ($(row_conv)+(\xmid,0)$) {Conv};
\node[linear, anchor=north] (lin_v) at ($(row_linear)+(\xmid,0)$) {Linear};

\draw[arrow]
  (conv_v.north) -- (delta.south)
  node[
    pos=1,
    anchor=north west,
    xshift=1mm,
    yshift=-1.5mm
    ] {$v$};

\node[act, anchor=north] (act_b) at ($(row_conv)+(\xright,0)$) {Activation};
\node[linear, anchor=north] (lin_b) at ($(row_linear)+(\xright,0)$) {Linear};
\draw[arrow] (lin_b.north) -- (act_b.south);

\draw[arrow]
  (act_b.north) -- ($(delta.south)+(\xright,0)$)
  node[
    pos=1,
    anchor=north west,
    xshift=1mm,
    yshift=-1.5mm
  ] {$\alpha, \eta, \theta$};

\coordinate (input_bottom) at ($(lin_v.south)+(0,-15mm)$);
\coordinate (split) at ($(input_bottom)+(0,10mm)$);

\draw[thick] (input_bottom) -- (split);
\draw[arrow]
    (split)
        -| (lin_q.south);
\draw[arrow] (split) -- (lin_v.south);
\draw[arrow]
    (split)
        -| (lin_b.south);

\draw[arrow] (lin_q) -- (conv_q);
\draw[arrow] (conv_q) -- (l2);

\draw[arrow] (lin_v) -- (conv_v);

\draw[arrow] (delta) -- (lnr);
\draw[arrow] (lnr) -- (linr);
\draw[arrow] (linr) -- ++(0,15mm);

\begin{pgfonlayer}{background}
\node[
  draw,
  rounded corners,
  thick,
  fill=background!20,
  fit=(lin_q)(lin_v)(lin_b)(linr),
  inner sep=8mm
] (rightblock) {};
\end{pgfonlayer}

\end{tikzpicture}%
  }%
    \caption{
      Overview of the model architecture with the momentum optimizer as the sequence modeling layer. The variant based on gradient descent uses only the $\alpha$ and $\theta$ gates, and the variants without the decay gate do not use $\alpha$. The activation is a sigmoid for $\eta$ and for $\theta = \lambda\sigma_t$, and the parameterization of Appendix~\ref{appendix:chunkwise-gd} for $\alpha$.
    }
    \label{fig:model-architecture}
  \end{center}
\end{figure}

\newsavebox{\tabarch}\newsavebox{\tabtput}
\sbox{\tabarch}{\small\begin{tabular}[b]{@{}ll@{}}
  \toprule
  \bfseries Parameter & \bfseries Value \\
  \midrule
  Number of layers     & 22 \\
  Hidden size          & 1024 \\
  Number of heads      & 8 \\
  Hidden ratio (MLP)   & 4 \\
  Short convolution size & 4 \\
  \bottomrule
\end{tabular}}
\sbox{\tabtput}{\small\begin{tabular}[b]{@{}lcccc@{}}
  \toprule
  \bfseries Model & $C=16$ & $C=32$ & $C=64$ & $C=128$ \\
  \midrule
  GD       & 110{,}700 & 116{,}400 & 117{,}500 & 115{,}200 \\
  Momentum & 94{,}100 & 105{,}700 & 107{,}200 & 102{,}500 \\
  \midrule
  DeltaNet       & -- & -- & 125{,}000 & -- \\
  Gated DeltaNet & -- & -- & 119{,}200 & -- \\
  \bottomrule
\end{tabular}}
\begin{table}[H]
  \centering
  \begin{minipage}[b]{\wd\tabarch}
    \caption{Model architecture hyperparameters.}
    \label{table:arch-hyperparams}
    \usebox{\tabarch}
  \end{minipage}\hspace{3em}%
  \begin{minipage}[b]{\wd\tabtput}
    \caption{Training throughput per GPU (tokens/s) on NVIDIA GH200 (96 GB), with a per-device batch of 16 sequences. $C$ is the kernel chunk size.}
    \label{table:throughput}
    \usebox{\tabtput}
  \end{minipage}
\end{table}

\subsection{Chunkwise parallel computation for anchored gradient descent}
\label{appendix:chunkwise-gd}

In the anchored setting, all gradients within a chunk are computed w.r.t.\ the hidden state at the chunk boundary $S_{t'}$, where $t' = C\lfloor (t-1)/C \rfloor$ is the last position of the previous chunk. The internal learning rate is $\theta_t = \lambda \sigma_t$, where $\lambda$ is the base learning rate and $\sigma_t \in (0,1)$ is a data-dependent gate. The decay gate $\alpha_t \in (0,1)$ is parameterized per head as $\alpha_t = \exp\big({-}\exp(a)\,\mathrm{softplus}(w^\top x_t + b)\big)$ following~\cite{yang2025gateddeltanetworksimproving}, with $\exp(a)$ initialized uniformly in $(0, 16)$ and $b$ so that $\mathrm{softplus}(b)$ is log-uniform between $10^{-3}$ and $10^{-1}$:
\begin{align}
S_{t} = \alpha_t S_{t-1} - \theta_t  \nabla_S \frac{1}{2}\left\Vert f{\left(k_t; S \right)} - v_t\right\Vert^2_2 \bigr|_{S = S_{t'}}, \quad
o_{t} = f{\left(q_{t};S_{t}\right)}
\label{eqn:ttt-update-generic}
\end{align}
For a linear model $f(k; S) = Sk$, this gives:
\begin{align}
S_{t} = \alpha_t S_{t-1} - \theta_t \left(S_{t'} k_t - v_t\right) k_t^\top, \quad
o_{t} = S_{t} q_{t}
\end{align}
This can be computed using matrix multiplications.
Splitting the sequence into chunks of size $C$, let $S_{[k]} = S_{kC} \in \mathbb{R}^{d_v \times d_k}$ be the state at the end of chunk $k$, $Q_{[k]} = Q_{(k-1)C:kC} \in \mathbb{R}^{C \times d_k}$ the queries of chunk $k$, and $K_{[k]}$, $V_{[k]}$, $O_{[k]}$ defined similarly.
Let $\beta_i = \prod_{r=1}^{i} \alpha_{t'+r}$ be the cumulative decay from the chunk boundary to position $i$, and define the lower-triangular decay mask $\mathbf{D} \in \mathbb{R}^{C \times C}$ with $\mathbf{D}_{ij} = \frac{\beta_i}{\beta_j}$ for $i \geq j$ and $0$ otherwise. Then:
\begin{align}
U_{[k]} &= K_{[k]}S_{[k - 1]}^\top  - V_{[k]}, \quad \tilde{U}_{[k]} = \boldsymbol{\theta} \odot U_{[k]} \\
S_{[k]} &= \beta_C \cdot S_{[k - 1]} - \left(\mathbf{D}_{C,:} \odot \tilde{U}_{[k]}\right)^\top K_{[k]}\\
O_{[k]} &= \left(\boldsymbol{\beta} \odot Q_{[k]}\right) S_{[k - 1]}^\top - \left(Q_{[k]} K_{[k]}^\top \odot \mathbf{D} \right) \tilde{U}_{[k]}
\label{eqn:delta-update-chunk}
\end{align}
where $\boldsymbol{\beta} = [\beta_1, \dots, \beta_C]^\top$, $\boldsymbol{\theta} = [\theta_{t'+1}, \dots, \theta_{t'+C}]^\top$, $\tilde{U}_{[k]}$ is the learning-rate-weighted error, and $\mathbf{D}_{C,:}$ is the last row of $\mathbf{D}$.
Here $\odot$ is the Hadamard product, broadcast along the feature dimension.

\subsection{Chunkwise parallel computation for anchored momentum}
\label{appendix:chunkwise-mom}

We derive a formulation that computes all causal outputs within a chunk via
matrix multiplications, without materializing intermediate momentum or gradient
states.
In this subsection, $M_t$ denotes the memory state and $S_t$ the momentum state.
Consider a chunk starting at position $t'$ with anchors $M_{t'}$ and $S_{t'}$.
Similarly to the GD case, the per-token gradient is
\begin{equation}
    u_t = (M_{t'} k_t - v_t) k_t^\top = e_t k_t^\top,
    \label{eq:grad-rank1}
\end{equation}
where $e_t = M_{t'} k_t - v_t \in \mathbb{R}^{d_v}$ is the prediction error.
The update is:
\begin{align}
    S_t &= \eta_t S_{t-1} - \theta_t u_t, \label{eq:momentum-single} \\
    M_t &= \alpha_t M_{t-1} + S_t. \label{eq:memory-single}
\end{align}

We define prefix products for the decay coefficients:
\begin{equation}
    \beta^{(\alpha)}_t = \prod_{r=t'+1}^{t} \alpha_r,
    \qquad
    \beta^{(\eta)}_t = \prod_{r=t'+1}^{t} \eta_r,
    \qquad
    \beta^{(\alpha)}_{t'} = \beta^{(\eta)}_{t'} = 1.
\end{equation}
Unrolling the momentum recurrence \eqref{eq:momentum-single} yields:
\begin{equation}
    S_t = \beta^{(\eta)}_t S_{t'}
    - \sum_{i=t'+1}^{t} \frac{\beta^{(\eta)}_t}{\beta^{(\eta)}_i} \theta_i u_i.
    \label{eq:S-closed}
\end{equation}
Substituting into the memory update \eqref{eq:memory-single} gives the explicit
parameter states:
\begin{equation}
    M_t = \beta^{(\alpha)}_t M_{t'}
    + \underbrace{\sum_{r=t'+1}^{t} \frac{\beta^{(\alpha)}_t}{\beta^{(\alpha)}_r} \beta^{(\eta)}_r}_{\hat{C}_t} S_{t'}
    - \sum_{i=t'+1}^{t} \underbrace{\sum_{r=i}^{t} \frac{\beta^{(\alpha)}_t}{\beta^{(\alpha)}_r} \frac{\beta^{(\eta)}_r}{\beta^{(\eta)}_i}}_{C_{ti}} \theta_i u_i.
    \label{eq:M-closed}
\end{equation}

The causal outputs $o_t = M_t q_t$ follow from \eqref{eq:M-closed}:
\begin{equation}
    o_t = \beta^{(\alpha)}_t M_{t'} q_t
    + \hat{C}_t S_{t'} q_t
    - \sum_{i=t'+1}^{t} C_{ti} \theta_i (u_i q_t).
    \label{eq:o-oneshot}
\end{equation}
The key observation is that the term $u_i q_t$ can be simplified using the
rank-1 structure \eqref{eq:grad-rank1} and associativity of matrix multiplication:
\begin{equation}
    u_i q_t = (e_i k_i^\top) q_t = e_i (k_i^\top q_t).
    \label{eq:rank1-associativity}
\end{equation}
This avoids forming the $d_v \times d_k$ matrix $u_i$ explicitly.
In matrix form, we first compute the prediction error matrix $U_{[k]} \in \mathbb{R}^{C \times d_v}$ for the entire chunk in parallel. Using the initial memory state $M_{[k-1]}$:
\begin{equation}
    U_{[k]} = K_{[k]} M_{[k-1]}^\top - V_{[k]}.
\end{equation}
We define the causal decay matrices $\mathbf{A}, \mathbf{B} \in \mathbb{R}^{C \times C}$ derived from the cumulative products of the decay rates, masked by the lower-triangular causal mask $\mathbf{L} \in \mathbb{R}^{C \times C}$.
To ensure numerical stability, we compute these cumulative products in log space:
\begin{equation}
    \mathcal{L}^{(\alpha)}_i = \sum_{r=1}^i \log \alpha_r, \quad
    \mathcal{L}^{(\eta)}_i = \sum_{r=1}^i \log \eta_r.
\end{equation}
The matrices decompose as:
\begin{equation}
    \mathbf{A}_{ir} = \exp(\mathcal{L}^{(\alpha)}_i - \mathcal{L}^{(\alpha)}_r) \odot \mathbf{L}, \quad
    \mathbf{B}_{rj} = \exp(\mathcal{L}^{(\eta)}_r - \mathcal{L}^{(\eta)}_j) \odot \mathbf{L}.
\end{equation}
The combined decay mask $\mathbf{C} \in \mathbb{R}^{C \times C}$ and the initial state decay vector $\hat{\mathbf{c}} \in \mathbb{R}^C$ are:
\begin{equation}
    \mathbf{C} = \mathbf{A} \mathbf{B}, \quad
    \hat{\mathbf{c}} = \mathbf{A} \boldsymbol{\beta}^{(\eta)},
\end{equation}
where $\boldsymbol{\beta}^{(\eta)} \in \mathbb{R}^C$ is the vector of prefix products $\exp(\mathcal{L}^{(\eta)})$.
The output $O_{[k]} \in \mathbb{R}^{C \times d_v}$ is then obtained via matrix operations corresponding to the three terms in the recurrence. We define the weighted error matrix $\tilde{U}_{[k]} = \boldsymbol{\theta} \odot U_{[k]}$:
\begin{equation}
    O_{[k]} =
    \underbrace{\left(\boldsymbol{\beta}^{(\alpha)} \odot Q_{[k]}\right) M_{[k-1]}^\top}_{\text{Term 1}}
    + \underbrace{\left(\hat{\mathbf{c}} \odot Q_{[k]}\right) S_{[k-1]}^\top}_{\text{Term 2}}
    - \underbrace{\left( \mathbf{C} \odot (Q_{[k]}K_{[k]}^\top) \right) \tilde{U}_{[k]}}_{\text{Term 3}}.
\end{equation}
Finally, the states are updated using the last row of the decay matrices:
\begin{equation}
    \mathbf{d}^{(\eta)}_j = \frac{\beta^{(\eta)}_C}{\beta^{(\eta)}_j}, \quad
    \mathbf{d}^{(\alpha)}_j = \mathbf{C}_{Cj}.
\end{equation}
The boundary states $S_{[k]}$ and $M_{[k]}$ are updated as:
\begin{align}
    S_{[k]} &= \beta^{(\eta)}_C S_{[k-1]} - \left( \mathbf{d}^{(\eta)} \odot \tilde{U}_{[k]} \right)^\top K_{[k]}, \\
    M_{[k]} &= \beta^{(\alpha)}_C M_{[k-1]} + \hat{c}_C S_{[k-1]} - \left( \mathbf{d}^{(\alpha)} \odot \tilde{U}_{[k]} \right)^\top K_{[k]}.
\end{align}

\subsection{Computing the stability-aware step}
\label{appendix:derived-step-impl}

\paragraph{Choice of $c$.}
Replacing $\mathbf{H}$ with $K_{[k]}^\top K_{[k]}/C$, the step \eqref{eqn:derived-step} gives $\theta C \lambda_{\max} = c$, so along an eigendirection of $\mathbf{H}$ with eigenvalue $\lambda_i$, the error contracts by $|1 - c \lambda_i / \lambda_{\max}|$ per chunk.
A larger $c$ speeds up the directions with $\lambda_i < \lambda_{\max} / c$ and slows the ones above it, which overshoot.
The slowest direction, whose factor is $\rho^{\mathrm{(anch)}}_{\mathrm{GD}}$ in Proposition~\ref{prop:anch-gd-convergence}, is therefore either the one with $\lambda_{\min}$, which contracts by $1 - c/\kappa$, or the one with $\lambda_{\max}$, which contracts by $|1 - c|$.
These factors are equal at $c^\star = 2\kappa / (\kappa + 1)$, where $\rho^{\mathrm{(anch)}}_{\mathrm{GD}}$ is smallest.
For $c < c^\star$, $\rho^{\mathrm{(anch)}}_{\mathrm{GD}} = 1 - c/\kappa$, so the number of chunks after which it guarantees a given reduction of the error is approximately proportional to $\kappa / c$, and since $c^\star < 2$, $c = 1.9$ needs at most $2/1.9$ times as many chunks as $c^\star$.
At $c = 1.9$, the error along the direction with $\lambda_{\max}$ is multiplied by $1 - c = -0.9$ per chunk. This factor is an eigenvalue of the chunk transition $\mathbf{I} - \theta K_{[k]}^\top K_{[k]}$, which for $C = 1$ is the state-transition matrix of DeltaNet. Its eigenvalues are extended to $[-1, 1]$ in~\citet{grazzi2025unlockingstatetrackinglinearrnns}, since state tracking requires negative eigenvalues and a norm of at most $1$ keeps products of transitions bounded. The condition $c < 2$ gives the same range for chunks of any size, and $c$ is chosen near $2$ here for the contraction of the error.

\paragraph{Upper bound on $\lambda_{\max}$.}
Computing $\lambda_{\max}$ exactly in every chunk is not practical, so \eqref{eqn:derived-step} is implemented with an upper bound $\hat\lambda \geq \lambda_{\max}\big(K_{[k]}^\top K_{[k]}\big)$ in its place.
We use the Schatten-$8$ norm of the Gram matrix, $\hat\lambda = \big( \sum_i \lambda_i^8 \big)^{1/8} \geq \lambda_{\max}$, where $\lambda_i$ are the eigenvalues of $K_{[k]}^\top K_{[k]}$.
Since $K_{[k]}^\top K_{[k]}$ and $G = K_{[k]} K_{[k]}^\top \in \mathbb{R}^{C \times C}$ have the same nonzero eigenvalues, we compute the bound from $G$, which is the smaller of the two for $C \leq d_k$.
It equals $\Vert G^4 \Vert_F^{1/4}$, which takes two $C \times C$ matrix products after forming $G$ and no eigendecomposition. The normalizer recomputes quantities that the recurrent kernels already compute, so fusing it into these kernels could reduce the throughput overhead of Section~\ref{sec:architecture} further.
In the median chunk of each trained model, $\hat\lambda$ exceeds $\lambda_{\max}$ by at most $0.2\%$, since the spectrum of $K_{[k]}^\top K_{[k]}$ is concentrated in a few directions.
The normalizer is detached from the backward pass, and all models with the stability-aware $\lambda_{[k]}$ in this paper are trained this way.
On the trained models at $C = 64$, the resulting gradient is nearly parallel to that without detaching, with cosine similarity above $0.93$ for the key projections and $0.97$ for the decay gate.

\paragraph{Momentum.}
With a different $\eta_t$ at each position, we use \eqref{eqn:jury-first} and \eqref{eqn:jury-third} in the forms
\begin{align}
\prod_t \eta_t + \sum_r \prod_{s \leq r} \eta_s\, \lambda_{\max}\Big(\sum_t \theta_t \prod_{s > t} \eta_s\, k_t k_t^\top\Big) &< 1, \label{eqn:mom-first-strict} \\
\lambda_{\max}\Big(\sum_t \theta_t \sum_{r \geq t} \prod_{t < s \leq r} \eta_s\, k_t k_t^\top\Big) &< 2, \label{eqn:mom-third-strict}
\end{align}
where the inner sum in \eqref{eqn:mom-third-strict}, $w_t$, is the total weight with which momentum applies the gradient of position $t$ within the chunk.
Each bounds $\lambda_{\max}$ of a single weighted sum of $k_t k_t^\top$, so each has the form \eqref{eqn:chunk-stability} for reweighted keys, with the bound $2$ in \eqref{eqn:mom-third-strict} and, after rearranging, $(1 - \prod_t \eta_t) / \sum_r \prod_{s \leq r} \eta_s$ in \eqref{eqn:mom-first-strict}.
Each therefore gives a step \eqref{eqn:derived-step} with $c$ scaled by its bound over $2$, and the step is the smaller of the two.
For constant $\eta$, they imply \eqref{eqn:jury-first} and \eqref{eqn:jury-third}: with \eqref{eqn:dc-closed}, the left side of \eqref{eqn:mom-first-strict} is at least that of \eqref{eqn:jury-first}, since $\nu \leq C$, and \eqref{eqn:mom-third-strict} drops the nonnegative terms $2\eta^C$ and $d_C \lambda_{\max}$ from the right side of \eqref{eqn:jury-third}.
As \eqref{eqn:chunk-stability} does for anchored GD, these conditions keep the eigenvalues of the map of each chunk inside the unit disk, which can be shown by reducing each eigenvalue to the $2 \times 2$ case of Proposition~\ref{prop:anch-spectrum}.
The normalizer is detached from the keys and the decay gate but not from $\eta_t$: it divides out the factor by which momentum amplifies the step, and $\eta_t$ is trained through it.

\paragraph{Decay gate.}
The decay gate $\alpha_t$ multiplies the memory state at every position before the update, as detailed in Appendices~\ref{appendix:chunkwise-gd} and~\ref{appendix:chunkwise-mom}.
By the end of the chunk, it scales the state entering the chunk by $P$ and the write at position $t$ by $\gamma_t = \prod_{s > t} \alpha_s$.
For anchored gradient descent, the chunk therefore maps the error by $P\,\mathbf{I} - \sum_t \theta_t \gamma_t k_t k_t^\top$, up to a constant term from the decay that does not depend on the error and therefore does not affect stability.
Since $P < 1$, its eigenvalues lie in $(-1, 1)$ exactly when $\lambda_{\max}\big(\sum_t \theta_t \gamma_t k_t k_t^\top\big) < 1 + P$.
This is \eqref{eqn:chunk-stability} for the keys $\sqrt{\gamma_t}\, k_t$ with $2$ replaced by $1 + P$, and \eqref{eqn:derived-step} applies to the same keys with $c$ replaced by $c (1 + P) / 2$.
With momentum, the decay after position $r$ scales the update applied at $r$.
In \eqref{eqn:mom-third-strict}, the inner sum becomes $\sum_{r \geq t} \gamma_r \prod_{t < s \leq r} \eta_s$ and the bound $2$ becomes $1 + P$.
In \eqref{eqn:mom-first-strict}, the first sum becomes $\sum_r \gamma_r \prod_{s \leq r} \eta_s$, while $\prod_t \eta_t$ and the weights $\prod_{s > t} \eta_s$ are unchanged, since the decay does not act on the momentum state.
In the first chunk, the state is $0$, so the error map is $\mathbf{I} - \sum_t \theta_t \gamma_t k_t k_t^\top$ and $P$ becomes $1$ in both methods.

\paragraph{Gate offset.}
Early in training, the stability-aware $\lambda_{[k]}$ with $\sigma_t \approx 0.5$ can give a step larger than the one that minimizes the error of the memory.
The logits of $\sigma_t$ therefore get a fixed per-head offset $b \leq 0$, set once on the first training batch so that it scales the mean of $\sigma_t$ by $s^\star \in (0, 1]$, the scale of the step at which the memory best predicts each chunk before writing it.
The offset does not limit the step, which can still reach $\lambda_{[k]}$.

\section{Model evaluation results}
\label{appendix:appendix-d}

For language model pretraining, we follow the setup in~\citet{yang2025gateddeltanetworksimproving} and~\citet{behrouz2025atlaslearningoptimallymemorize}.
Models of 370M parameters are pretrained on 15B tokens from FineWeb-Edu~\cite{penedo2024finewebdatasetsdecantingweb} with sequence length 4K and batch size of 0.5M tokens,
with a peak learning rate of $4 \cdot 10^{-4}$ and a weight decay of $0.1$.
DeltaNet and Gated DeltaNet share the hyperparameters of Table~\ref{table:arch-hyperparams}, and our models differ from them in size by less than $0.2\%$: anchored GD adds $0.09$M parameters to DeltaNet without the decay gate and to Gated DeltaNet with it, and the momentum gate $\eta_t$ adds another $0.18$M.
All experiments use AdamW with a cosine schedule, a warm-up of 0.5B tokens, and $\left( \beta_1, \beta_2 \right) = (0.9, 0.95)$.
All models are evaluated zero-shot with the LM Evaluation Harness~\cite{eval-harness}. WikiText perplexity is word-level, and Avg.\ is the mean of the seven accuracies.

The MAD models have two blocks, each a memory layer followed by a SwiGLU MLP, with model dimension 128 and one head. They are trained and scored as in the MAD code~\cite{poli2024mechanisticdesignscalinghybrid}, with each task configuration at its best learning rate and weight decay.

\begin{table}[h!]
  \caption{MAD scores of anchored GD and anchored momentum without the decay gate, over chunk sizes $C$ and base learning rates $\lambda$, and with the stability-aware step $\lambda_{[k]}$ of Section~\ref{sec:derived-step} in place of $\lambda$. Each score is the best run over the outer learning rate and weight decay for each configuration of a task, averaged over the configurations of the task. Bold marks the best value in each column for each method. ICR and Noisy ICR are saturated and are not marked.}
  \label{table:mad-comparison-ttt}
  \centering
  \begin{small}
      \begin{tabular}{@{}l|cccccc|c}
        \toprule
        \bfseries Model
        & Compression
        & \makecell{Fuzzy \\ ICR}
        & ICR
        & Memorization
        & \makecell{Noisy \\ ICR}
        & \makecell{Selective \\ copying}
        & Average \\
        \midrule
        GD: & & & & & & & \\
        $C=16$, $\lambda=0.001$ & 31.15 & 44.56 & 99.98 & 66.24 & 99.96 & 86.02 & 71.32 \\
        $C=16$, $\lambda=0.01$ & 41.47 & 47.04 & 99.95 & 74.89 & 99.96 & 88.87 & 75.36 \\
        $C=16$, $\lambda=0.1$ & 41.18 & 47.18 & 99.95 & 75.93 & 99.96 & 98.06 & \textbf{77.04} \\
        $C=16$, $\lambda=1$ & 41.19 & 42.08 & 99.97 & 71.61 & 99.98 & 78.40 & 72.21 \\
        $C=16$, $\lambda_{[k]}$ & 40.97 & 43.70 & 99.98 & 72.79 & 99.97 & \textbf{98.49} & 75.98 \\
        \addlinespace
        $C=32$, $\lambda=0.001$ & 33.94 & 45.93 & 99.97 & 65.47 & 99.97 & 87.09 & 72.06 \\
        $C=32$, $\lambda=0.01$ & 42.49 & 47.38 & 99.97 & 74.96 & 99.95 & 90.73 & 75.91 \\
        $C=32$, $\lambda=0.1$ & 42.65 & 46.86 & 99.95 & 74.22 & 99.96 & 97.26 & 76.82 \\
        $C=32$, $\lambda=1$ & 37.52 & 43.19 & 99.96 & 70.71 & 99.96 & 73.68 & 70.84 \\
        $C=32$, $\lambda_{[k]}$ & 41.77 & 45.73 & 99.95 & 73.80 & 99.94 & 97.06 & 76.38 \\
        \addlinespace
        $C=64$, $\lambda=0.001$ & 33.03 & 42.30 & 99.97 & 68.77 & 99.97 & 85.68 & 71.62 \\
        $C=64$, $\lambda=0.01$ & 41.84 & 45.60 & 99.96 & 75.45 & 99.97 & 89.94 & 75.46 \\
        $C=64$, $\lambda=0.1$ & 42.30 & \textbf{47.78} & 99.95 & 74.29 & 99.95 & 94.68 & 76.49 \\
        $C=64$, $\lambda=1$ & 39.21 & 40.27 & 99.93 & 70.80 & 99.95 & 80.22 & 71.73 \\
        $C=64$, $\lambda_{[k]}$ & 41.89 & 44.03 & 99.94 & 73.81 & 99.95 & 93.68 & 75.55 \\
        \addlinespace
        $C=128$, $\lambda=0.001$ & 31.57 & 45.57 & 99.96 & 66.42 & 99.98 & 83.40 & 71.15 \\
        $C=128$, $\lambda=0.01$ & 39.83 & 46.02 & 99.96 & \textbf{76.91} & 99.96 & 87.25 & 74.99 \\
        $C=128$, $\lambda=0.1$ & \textbf{43.01} & 46.12 & 99.94 & 73.98 & 99.95 & 93.05 & 76.01 \\
        $C=128$, $\lambda=1$ & 39.10 & 42.80 & 99.93 & 70.71 & 99.95 & 93.62 & 74.35 \\
        $C=128$, $\lambda_{[k]}$ & 42.60 & 43.33 & 99.94 & 74.59 & 99.95 & 89.11 & 74.92 \\
        \midrule
        Momentum: & & & & & & & \\
        $C=16$, $\lambda=0.001$ & 38.88 & 46.52 & 99.95 & 66.63 & 99.96 & 97.45 & 74.90 \\
        $C=16$, $\lambda=0.01$ & 39.86 & 47.09 & 99.95 & 71.28 & 99.96 & 97.87 & 76.00 \\
        $C=16$, $\lambda=0.1$ & 41.54 & 45.18 & 99.95 & 71.26 & 99.96 & 97.28 & 75.86 \\
        $C=16$, $\lambda=1$ & 38.91 & 39.01 & 90.88 & 69.83 & 99.98 & 75.78 & 69.06 \\
        $C=16$, $\lambda_{[k]}$ & 40.95 & 46.19 & 99.97 & 72.38 & 99.97 & 97.77 & 76.20 \\
        \addlinespace
        $C=32$, $\lambda=0.001$ & 39.33 & 47.79 & 99.95 & 66.69 & 99.95 & 96.62 & 75.05 \\
        $C=32$, $\lambda=0.01$ & 40.73 & \textbf{47.98} & 99.94 & 71.12 & 99.95 & 96.36 & 76.01 \\
        $C=32$, $\lambda=0.1$ & 41.32 & 43.55 & 99.94 & 71.42 & 99.95 & 93.34 & 74.92 \\
        $C=32$, $\lambda=1$ & 36.76 & 38.01 & 90.85 & 69.25 & 94.73 & 75.70 & 67.55 \\
        $C=32$, $\lambda_{[k]}$ & 42.20 & 45.08 & 99.95 & 72.22 & 99.94 & 97.22 & 76.10 \\
        \addlinespace
        $C=64$, $\lambda=0.001$ & 37.16 & 44.83 & 99.95 & 65.93 & 99.95 & 95.52 & 73.89 \\
        $C=64$, $\lambda=0.01$ & 42.32 & 45.12 & 99.95 & 72.13 & 99.95 & 93.91 & 75.56 \\
        $C=64$, $\lambda=0.1$ & 42.36 & 45.08 & 99.95 & 71.90 & 99.95 & 88.99 & 74.71 \\
        $C=64$, $\lambda=1$ & 37.80 & 40.99 & 99.93 & 68.99 & 99.93 & 81.67 & 71.55 \\
        $C=64$, $\lambda_{[k]}$ & \textbf{42.67} & 44.84 & 99.93 & \textbf{73.63} & 99.94 & 97.64 & \textbf{76.44} \\
        \addlinespace
        $C=128$, $\lambda=0.001$ & 37.70 & 45.73 & 99.95 & 66.87 & 99.95 & \textbf{97.94} & 74.69 \\
        $C=128$, $\lambda=0.01$ & 41.51 & 46.60 & 99.95 & 70.58 & 99.91 & 96.63 & 75.86 \\
        $C=128$, $\lambda=0.1$ & 42.27 & 42.37 & 99.94 & 71.12 & 99.95 & 92.81 & 74.74 \\
        $C=128$, $\lambda=1$ & 38.22 & 42.04 & 99.94 & 69.17 & 99.95 & 88.65 & 72.99 \\
        $C=128$, $\lambda_{[k]}$ & 41.97 & 43.76 & 99.95 & 72.74 & 99.95 & 97.79 & 76.03 \\
        \bottomrule
      \end{tabular}
  \end{small}
\end{table}

\begin{table}[h!]
  \caption{MAD scores of other recent models and of anchored GD and anchored momentum without the decay gate at $C = 16$, with the stability-aware step $\lambda_{[k]}$ of Section~\ref{sec:derived-step} in place of a searched $\lambda$, scored as in Table~\ref{table:mad-comparison-ttt}. Bold marks the best value in each column.}
  \label{table:mad-comparison-all}
    \centering
    \begin{small}
        \begin{tabular}{@{}l|cccccc|c}
        \toprule
        \bfseries Model
        & Compression
        & \makecell{Fuzzy \\ ICR}
        & ICR
        & Memorization
        & \makecell{Noisy \\ ICR}
        & \makecell{Selective \\ copying}
        & Average \\
          \midrule
          Transformer & 33.38 & 33.74 & \textbf{100.00} & 86.75 & \textbf{99.99} & 99.41 & 75.55 \\
          DeltaNet & 43.20 & 39.82 & 99.99 & 65.20 & \textbf{99.99} & \textbf{99.92} & 74.69 \\
          Mamba & \textbf{51.11} & 10.45 & 99.18 & \textbf{89.16} & 96.46 & 86.11 & 72.08 \\
          Gated DeltaNet & 44.54 & 34.75 & 99.99 & 81.41 & \textbf{99.99} & 98.83 & \textbf{76.58} \\
          \midrule
          GD & 40.97 & 43.70 & 99.98 & 72.79 & 99.97 & 98.49 & 75.98 \\
          Momentum & 40.95 & \textbf{46.19} & 99.97 & 72.38 & 99.97 & 97.77 & 76.20 \\
          \bottomrule
        \end{tabular}
    \end{small}
\end{table}

\begin{table}[h!]
  \caption{Language modeling evaluation of the stability-aware $\lambda_{[k]}$ against the searched base learning rate $\lambda$, for anchored GD with and without the decay gate, pretrained on 15B tokens from FineWeb-Edu with 370M parameters. In the rows labelled $\lambda_{[k]}$, $\lambda$ is replaced by the stability-aware step $\lambda_{[k]}$ of Section~\ref{sec:derived-step}, in its variant for the decay gate where the gate is present. Bold marks the best and underline the second-best value in each column within each chunk size. $\lambda = 1$ diverged at every chunk size and is omitted.}
  \label{table:derived-step}
  \begin{center}
    \begin{small}
        \setlength{\tabcolsep}{3.3pt}
        \begin{tabular}{@{}l|cc|ccccccc|c}
          \toprule
         \bfseries Model
         & \makecell{ \bfseries Wiki. \\ ppl~$\downarrow$}
         & \makecell{ \bfseries LMB. \\ ppl~$\downarrow$}
         & \makecell{ \bfseries LMB. \\ acc~$\uparrow$}
         & \makecell{ \bfseries PIQA \\ acc~$\uparrow$}
         & \makecell{ \bfseries Hella. \\ acc\_n~$\uparrow$}
         & \makecell{ \bfseries Wino. \\ acc~$\uparrow$}
         & \makecell{ \bfseries ARC-e. \\ acc~$\uparrow$}
         & \makecell{ \bfseries ARC-c. \\ acc\_n~$\uparrow$}
         & \makecell{ \bfseries SIQA \\ acc~$\uparrow$}
         & \makecell{ \bfseries Avg.} \\
          \midrule
          \multicolumn{11}{@{}l}{\itshape GD, no gate} \\
          $C=16$, $\lambda=0.001$ & 39.36 & 149.26 & 16.88 & 62.95 & 32.69 & 50.36 & 50.08 & 23.81 & 36.08 & 38.98 \\
          $C=16$, $\lambda=0.01$ & 36.88 & 111.98 & 18.79 & \underline{63.71} & 33.41 & \underline{51.38} & 51.89 & 24.57 & \underline{37.21} & 40.14 \\
          $C=16$, $\lambda=0.1$ & \underline{33.07} & \underline{75.74} & \underline{22.18} & 63.60 & \underline{35.22} & 50.75 & \underline{54.04} & \underline{25.68} & \textbf{37.26} & \underline{41.25} \\
          $C=16$, $\lambda_{[k]}$ & \textbf{32.54} & \textbf{64.17} & \textbf{24.18} & \textbf{64.47} & \textbf{35.76} & \textbf{52.33} & \textbf{54.38} & \textbf{26.37} & 37.10 & \textbf{42.08} \\
          \addlinespace
          $C=32$, $\lambda=0.001$ & 39.33 & 134.13 & 18.22 & 63.22 & 32.54 & \underline{49.72} & 51.43 & \underline{25.00} & 35.41 & 39.37 \\
          $C=32$, $\lambda=0.01$ & 37.18 & 112.81 & 19.06 & 63.71 & 33.50 & \textbf{50.67} & 52.36 & 23.98 & 36.95 & 40.03 \\
          $C=32$, $\lambda=0.1$ & \underline{33.43} & \underline{75.92} & \underline{21.73} & \textbf{64.74} & \underline{35.13} & 49.25 & \underline{52.69} & 24.66 & \textbf{37.36} & \underline{40.80} \\
          $C=32$, $\lambda_{[k]}$ & \textbf{32.89} & \textbf{67.62} & \textbf{24.72} & \underline{64.42} & \textbf{35.57} & 48.62 & \textbf{54.67} & \textbf{25.34} & \underline{37.21} & \textbf{41.51} \\
          \addlinespace
          $C=64$, $\lambda=0.001$ & 39.81 & 139.21 & 17.43 & 62.73 & 32.68 & \underline{51.46} & 50.59 & \underline{24.66} & 35.98 & 39.36 \\
          $C=64$, $\lambda=0.01$ & 37.50 & 120.69 & 17.91 & 63.06 & 33.79 & \textbf{52.41} & 51.77 & 24.06 & \underline{36.69} & 39.96 \\
          $C=64$, $\lambda=0.1$ & \underline{33.93} & \underline{88.79} & \underline{20.43} & \textbf{64.09} & \underline{34.26} & 50.91 & \underline{52.19} & \underline{24.66} & \textbf{36.80} & \underline{40.48} \\
          $C=64$, $\lambda_{[k]}$ & \textbf{33.86} & \textbf{87.63} & \textbf{21.41} & \underline{63.71} & \textbf{34.83} & 48.22 & \textbf{53.20} & \textbf{25.85} & 36.59 & \textbf{40.55} \\
          \addlinespace
          $C=128$, $\lambda=0.001$ & 39.83 & 136.87 & 17.81 & \underline{63.49} & 32.52 & \textbf{52.49} & \underline{50.46} & \textbf{25.60} & 35.11 & 39.64 \\
          $C=128$, $\lambda=0.01$ & \underline{38.02} & \underline{116.72} & \underline{18.57} & \textbf{64.31} & \underline{32.97} & 51.07 & \textbf{53.11} & 24.40 & \underline{35.26} & \underline{39.96} \\
          $C=128$, $\lambda=0.1$ & 55.46 & 260.91 & 14.38 & 60.34 & 29.39 & 48.70 & 46.21 & 23.46 & \underline{35.26} & 36.82 \\
          $C=128$, $\lambda_{[k]}$ & \textbf{35.05} & \textbf{96.13} & \textbf{19.79} & \underline{63.49} & \textbf{34.24} & \underline{51.22} & 50.34 & \underline{24.91} & \textbf{37.21} & \textbf{40.17} \\
          \midrule
          \multicolumn{11}{@{}l}{\itshape GD, decay gate} \\
          $C=16$, $\lambda=0.001$ & 30.36 & 47.10 & 28.84 & 66.32 & 38.44 & \textbf{51.46} & 56.06 & \textbf{27.13} & 37.77 & 43.72 \\
          $C=16$, $\lambda=0.01$ & 29.78 & 44.40 & \underline{29.19} & \underline{66.70} & \underline{39.02} & \underline{50.91} & \underline{56.61} & 26.62 & 37.67 & 43.82 \\
          $C=16$, $\lambda=0.1$ & \underline{29.34} & \underline{42.79} & \textbf{29.56} & 66.65 & \textbf{39.29} & 49.80 & 55.51 & \underline{26.71} & \textbf{39.71} & \underline{43.89} \\
          $C=16$, $\lambda_{[k]}$ & \textbf{28.85} & \textbf{42.33} & 28.82 & \textbf{66.81} & \textbf{39.29} & 49.57 & \textbf{57.74} & 26.11 & \underline{39.05} & \textbf{43.91} \\
          \addlinespace
          $C=32$, $\lambda=0.001$ & 30.27 & 50.61 & 27.73 & \textbf{66.32} & 38.27 & \textbf{53.12} & 55.22 & 25.94 & 37.67 & 43.47 \\
          $C=32$, $\lambda=0.01$ & 29.79 & 43.96 & \textbf{29.44} & \underline{66.27} & 38.76 & 48.30 & \underline{55.39} & \underline{26.37} & 38.18 & 43.24 \\
          $C=32$, $\lambda=0.1$ & \underline{29.11} & \underline{43.61} & 28.53 & 66.05 & \underline{39.53} & 50.12 & 55.09 & \underline{26.37} & \underline{38.84} & \underline{43.50} \\
          $C=32$, $\lambda_{[k]}$ & \textbf{28.73} & \textbf{42.60} & \underline{28.66} & 66.05 & \textbf{39.70} & \underline{50.91} & \textbf{56.10} & \textbf{27.05} & \textbf{39.10} & \textbf{43.94} \\
          \addlinespace
          $C=64$, $\lambda=0.001$ & 30.30 & 47.74 & 28.72 & 65.83 & 38.33 & \textbf{52.41} & \textbf{57.20} & 27.39 & 37.67 & \textbf{43.93} \\
          $C=64$, $\lambda=0.01$ & 30.26 & 43.97 & 28.99 & \textbf{67.25} & 38.84 & 49.80 & 56.19 & \textbf{28.07} & \textbf{38.08} & \underline{43.89} \\
          $C=64$, $\lambda=0.1$ & \underline{29.54} & \underline{43.04} & \textbf{29.92} & \underline{65.89} & \textbf{39.11} & \underline{50.12} & 54.80 & 26.88 & 37.46 & 43.45 \\
          $C=64$, $\lambda_{[k]}$ & \textbf{29.27} & \textbf{42.47} & \underline{29.58} & 65.29 & \underline{39.01} & 49.64 & \underline{57.07} & \underline{27.73} & \underline{37.72} & 43.72 \\
          \addlinespace
          $C=128$, $\lambda=0.001$ & 30.37 & 47.17 & 28.45 & \underline{66.43} & 38.64 & 50.67 & \textbf{56.90} & \textbf{27.30} & 37.87 & \underline{43.75} \\
          $C=128$, $\lambda=0.01$ & \underline{29.93} & \underline{41.95} & \underline{29.58} & \underline{66.43} & \underline{38.99} & \textbf{52.17} & 56.40 & \underline{26.88} & \underline{38.18} & \textbf{44.09} \\
          $C=128$, $\lambda=0.1$ & 31.88 & 50.65 & 27.32 & 65.29 & 37.25 & \underline{50.91} & 54.76 & 26.54 & 37.51 & 42.80 \\
          $C=128$, $\lambda_{[k]}$ & \textbf{29.39} & \textbf{41.55} & \textbf{29.63} & \textbf{66.87} & \textbf{39.54} & 48.38 & \underline{56.82} & 26.45 & \textbf{38.59} & \underline{43.75} \\
          \bottomrule
        \end{tabular}
    \end{small}
  \end{center}
\end{table}

\begin{table}[h!]
  \caption{As Table~\ref{table:derived-step}, for anchored momentum, with the stability-aware $\lambda_{[k]}$ in its variant for momentum. $\lambda = 0.1$ diverged at $C \geq 32$ with and without the decay gate and is omitted there. $\lambda = 1$ diverged at every chunk size with and without the gate and is omitted.}
  \label{table:derived-step-mom}
  \begin{center}
    \begin{small}
        \setlength{\tabcolsep}{3.3pt}
        \begin{tabular}{@{}l|cc|ccccccc|c}
          \toprule
         \bfseries Model
         & \makecell{ \bfseries Wiki. \\ ppl~$\downarrow$}
         & \makecell{ \bfseries LMB. \\ ppl~$\downarrow$}
         & \makecell{ \bfseries LMB. \\ acc~$\uparrow$}
         & \makecell{ \bfseries PIQA \\ acc~$\uparrow$}
         & \makecell{ \bfseries Hella. \\ acc\_n~$\uparrow$}
         & \makecell{ \bfseries Wino. \\ acc~$\uparrow$}
         & \makecell{ \bfseries ARC-e. \\ acc~$\uparrow$}
         & \makecell{ \bfseries ARC-c. \\ acc\_n~$\uparrow$}
         & \makecell{ \bfseries SIQA \\ acc~$\uparrow$}
         & \makecell{ \bfseries Avg.} \\
          \midrule
                    \multicolumn{11}{@{}l}{\itshape Momentum, no gate} \\
          $C=16$, $\lambda=0.001$ & 38.73 & 119.29 & 18.42 & 63.06 & 32.87 & 50.20 & 50.97 & 24.83 & 35.47 & 39.40 \\
          $C=16$, $\lambda=0.01$ & 34.87 & 81.10 & 22.24 & 64.09 & 34.50 & \underline{51.07} & 52.99 & \underline{26.02} & 36.49 & 41.06 \\
          $C=16$, $\lambda=0.1$ & \underline{32.26} & \underline{69.01} & \underline{25.09} & \underline{64.74} & \underline{35.53} & 49.64 & \textbf{55.18} & \textbf{26.54} & \underline{37.21} & \underline{41.99} \\
          $C=16$, $\lambda_{[k]}$ & \textbf{31.75} & \textbf{55.17} & \textbf{27.40} & \textbf{65.34} & \textbf{36.32} & \textbf{52.41} & \underline{53.70} & \textbf{26.54} & \textbf{37.77} & \textbf{42.78} \\
          \addlinespace
          $C=32$, $\lambda=0.001$ & 38.56 & 128.03 & 18.49 & 62.84 & 32.99 & \textbf{51.22} & 52.44 & 24.83 & 36.13 & 39.85 \\
          $C=32$, $\lambda=0.01$ & \underline{34.68} & \underline{80.91} & \underline{22.39} & \underline{63.66} & \underline{34.87} & \underline{50.51} & \underline{53.32} & \textbf{26.19} & \underline{36.18} & \underline{41.02} \\
          $C=32$, $\lambda_{[k]}$ & \textbf{32.68} & \textbf{59.20} & \textbf{25.81} & \textbf{64.96} & \textbf{35.80} & 49.33 & \textbf{54.04} & \underline{25.51} & \textbf{36.59} & \textbf{41.72} \\
          \addlinespace
          $C=64$, $\lambda=0.001$ & 38.84 & 122.57 & 18.30 & \underline{63.82} & 32.70 & \textbf{50.99} & 51.52 & \underline{24.49} & 35.41 & 39.60 \\
          $C=64$, $\lambda=0.01$ & \underline{34.97} & \underline{87.17} & \underline{21.68} & 63.33 & \underline{34.24} & \underline{50.43} & \underline{51.64} & 24.23 & \underline{36.34} & \underline{40.27} \\
          $C=64$, $\lambda_{[k]}$ & \textbf{33.33} & \textbf{74.85} & \textbf{23.09} & \textbf{64.85} & \textbf{35.21} & 50.12 & \textbf{54.04} & \textbf{26.71} & \textbf{36.85} & \textbf{41.55} \\
          \addlinespace
          $C=128$, $\lambda=0.001$ & 39.42 & 137.66 & 18.09 & 62.57 & 32.51 & 50.20 & 51.05 & \textbf{25.85} & \underline{36.54} & 39.54 \\
          $C=128$, $\lambda=0.01$ & \underline{35.06} & \underline{95.17} & \underline{20.42} & \textbf{64.91} & \underline{34.39} & \textbf{51.78} & \textbf{52.36} & 24.83 & 36.39 & \underline{40.72} \\
          $C=128$, $\lambda_{[k]}$ & \textbf{34.62} & \textbf{83.92} & \textbf{21.35} & \underline{63.82} & \textbf{34.95} & \underline{50.99} & \underline{51.56} & \underline{25.68} & \textbf{36.80} & \textbf{40.73} \\
          \midrule
          \multicolumn{11}{@{}l}{\itshape Momentum, decay gate} \\
          $C=16$, $\lambda=0.001$ & 29.74 & 40.26 & 30.41 & \underline{66.32} & 38.49 & \textbf{51.30} & 56.44 & 27.05 & \textbf{39.15} & \underline{44.17} \\
          $C=16$, $\lambda=0.01$ & 29.33 & 39.05 & 30.35 & 65.56 & 39.19 & 49.96 & \underline{57.15} & 26.54 & 37.46 & 43.74 \\
          $C=16$, $\lambda=0.1$ & \textbf{28.45} & \textbf{37.80} & \textbf{30.74} & 65.67 & \textbf{39.86} & \underline{51.14} & 56.73 & \textbf{27.99} & 36.59 & 44.10 \\
          $C=16$, $\lambda_{[k]}$ & \underline{28.65} & \underline{38.49} & \underline{30.51} & \textbf{66.43} & \underline{39.75} & 50.67 & \textbf{57.95} & \underline{27.30} & \underline{38.13} & \textbf{44.39} \\
          \addlinespace
          $C=32$, $\lambda=0.001$ & 29.74 & 40.68 & 29.83 & \underline{65.89} & 38.85 & \underline{49.88} & 56.73 & \textbf{27.73} & \underline{38.38} & 43.90 \\
          $C=32$, $\lambda=0.01$ & \underline{29.38} & \textbf{36.79} & \underline{31.17} & \textbf{66.76} & \underline{38.95} & \underline{49.88} & \underline{57.95} & \underline{27.39} & 37.51 & \underline{44.23} \\
          $C=32$, $\lambda_{[k]}$ & \textbf{28.73} & \underline{37.22} & \textbf{31.54} & 65.83 & \textbf{39.62} & \textbf{51.70} & \textbf{59.34} & 26.96 & \textbf{38.69} & \textbf{44.81} \\
          \addlinespace
          $C=64$, $\lambda=0.001$ & 29.92 & 41.31 & 29.65 & 65.72 & 38.66 & 51.62 & 56.44 & 26.45 & \textbf{39.10} & 43.95 \\
          $C=64$, $\lambda=0.01$ & \underline{29.54} & \textbf{37.16} & \textbf{30.93} & \textbf{66.59} & \textbf{39.68} & \underline{51.78} & \underline{57.49} & \underline{26.88} & \underline{38.69} & \textbf{44.58} \\
          $C=64$, $\lambda_{[k]}$ & \textbf{28.84} & \underline{39.00} & \underline{30.06} & \underline{66.27} & \underline{39.19} & \textbf{52.57} & \textbf{57.53} & \textbf{27.65} & 37.56 & \underline{44.40} \\
          \addlinespace
          $C=128$, $\lambda=0.001$ & 29.79 & 41.99 & 29.75 & \underline{66.10} & 38.27 & 50.36 & 55.09 & \textbf{27.56} & \underline{38.69} & 43.69 \\
          $C=128$, $\lambda=0.01$ & \underline{29.31} & \textbf{38.01} & \textbf{30.62} & \textbf{67.03} & \underline{39.28} & \underline{51.22} & \underline{56.86} & \underline{27.22} & 37.72 & \underline{44.28} \\
          $C=128$, $\lambda_{[k]}$ & \textbf{28.80} & \underline{38.59} & \underline{30.58} & 65.94 & \textbf{39.72} & \textbf{52.64} & \textbf{57.37} & \textbf{27.56} & \textbf{38.74} & \textbf{44.65} \\
          \bottomrule
        \end{tabular}
    \end{small}
  \end{center}
\end{table}

\begin{table}[h!]
  \caption{Language modeling evaluation of the TTT-based and other recent models pretrained on 15B tokens from FineWeb-Edu with 370M to 400M parameters. The TTT-based models are anchored GD and anchored momentum, without and with the decay gate, at $C = 16$, with the stability-aware $\lambda_{[k]}$ of Section~\ref{sec:derived-step}. Bold marks the best and underline the second-best value in each column.}
  \label{table:pretrain-comparison-all}
  \begin{center}
    \begin{small}
        \setlength{\tabcolsep}{3.3pt}
        \begin{tabular}{@{}l|cc|ccccccc|c}
          \toprule
         \bfseries Model
         & \makecell{ \bfseries Wiki. \\ ppl~$\downarrow$}
         & \makecell{ \bfseries LMB. \\ ppl~$\downarrow$}
         & \makecell{ \bfseries LMB. \\ acc~$\uparrow$}
         & \makecell{ \bfseries PIQA \\ acc~$\uparrow$}
         & \makecell{ \bfseries Hella. \\ acc\_n~$\uparrow$}
         & \makecell{ \bfseries Wino. \\ acc~$\uparrow$}
         & \makecell{ \bfseries ARC-e. \\ acc~$\uparrow$}
         & \makecell{ \bfseries ARC-c. \\ acc\_n~$\uparrow$}
         & \makecell{ \bfseries SIQA \\ acc~$\uparrow$}
         & \makecell{ \bfseries Avg.} \\
          \midrule
          Transformer++                     & \textbf{26.27} & 40.18 & \textbf{33.32} & 65.83 & 39.54 & 52.09 & \underline{58.42} & \underline{27.56} & 38.02 & \underline{44.97} \\
          Mamba                             & 30.81 & 43.35 & 29.09 & 65.83 & 39.18 & 51.30 & 58.21 & 26.96 & 37.67 & 44.03 \\
          GLA                               & 32.93 & 57.58 & 26.63 & 65.78 & 37.10 & 50.67 & 55.56 & 25.51 & 37.56 & 42.69 \\
          DeltaNet                          & 29.75 & 51.68 & 28.10 & 65.23 & 37.74 & 50.75 & 55.01 & 26.79 & 36.95 & 42.94 \\
          Mamba2                            & 28.48 & 40.79 & 30.16 & \textbf{67.57} & \textbf{40.17} & 52.09 & 57.74 & 27.30 & \textbf{39.15} & 44.88 \\
          Gated DeltaNet                    & \underline{28.22} & \textbf{36.85} & \underline{31.69} & \underline{67.41} & \underline{40.00} & 51.30 & \textbf{59.60} & \textbf{27.82} & 37.87 & \textbf{45.10} \\
          \midrule
          GD, no gate                       & 32.54 & 64.17 & 24.18 & 64.47 & 35.76 & \underline{52.33} & 54.38 & 26.37 & 37.10 & 42.08 \\
          Momentum, no gate                 & 31.75 & 55.17 & 27.40 & 65.34 & 36.32 & \textbf{52.41} & 53.70 & 26.54 & 37.77 & 42.78 \\
          GD, decay gate                    & 28.85 & 42.33 & 28.82 & 66.81 & 39.29 & 49.57 & 57.74 & 26.11 & \underline{39.05} & 43.91 \\
          Momentum, decay gate              & 28.65 & \underline{38.49} & 30.51 & 66.43 & 39.75 & 50.67 & 57.95 & 27.30 & 38.13 & 44.39 \\
          \bottomrule
        \end{tabular}
    \end{small}
  \end{center}
\end{table}

\FloatBarrier
\begin{table}[H]
  \caption{Teacher-forced needle-in-a-haystack scores, averaged over the three single-needle tasks of RULER~\cite{hsieh2024rulerwhatsrealcontext}, at context lengths from $1$K to $8$K tokens. The models are trained at $4$K tokens, and Transformer++ fails at $8$K, beyond the positions it was trained on. Anchored GD and anchored momentum use the decay gate and the stability-aware $\lambda_{[k]}$ at $C = 16$, as in Table~\ref{table:pretrain-comparison-all}. The score is the accuracy of the next-token predictions on the answer under teacher forcing, rescaled so that a random answer of the same format, a number or a UUID, scores $0$. Bold marks the best and underline the second-best value in each column.}
  \label{table:niah}
  \begin{center}
    \begin{small}
        \begin{tabular}{@{}l|cccc|c@{}}
          \toprule
          \bfseries Model & $1$K & $2$K & $4$K & $8$K & \bfseries Avg. \\
          \midrule
          Transformer++                     & \textbf{99.9} & \textbf{99.8} & \textbf{96.6} & 0.2 & 74.1 \\
          Mamba                             & 80.2 & 76.1 & 63.5 & 43.5 & 65.8 \\
          GLA                               & 84.5 & 57.3 & 26.1 & 9.5 & 44.3 \\
          DeltaNet                          & 97.5 & 94.9 & 73.3 & \underline{49.5} & 78.8 \\
          Mamba2                            & 97.8 & 95.8 & 71.6 & 35.4 & 75.2 \\
          Gated DeltaNet                    & \underline{99.0} & \underline{98.2} & \underline{93.1} & \textbf{64.6} & \textbf{88.7} \\
          \midrule
          GD, decay gate                    & 94.8 & 90.9 & 71.1 & 32.2 & 72.3 \\
          Momentum, decay gate              & 97.0 & 94.3 & 82.0 & 44.1 & \underline{79.3} \\
          \bottomrule
        \end{tabular}
    \end{small}
  \end{center}
\end{table}

\section{Further analysis of the trained models}
\label{appendix:trained-analysis}

\begin{figure}[h!]
  \centering
  \includegraphics{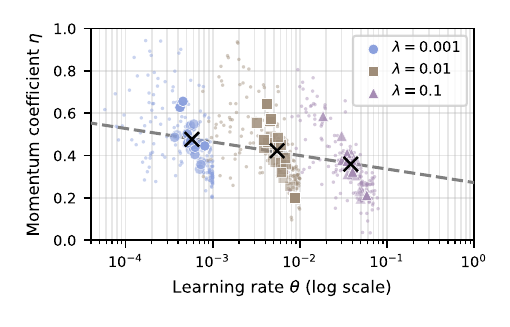}
  \caption{Mean $\theta$ and $\eta$ on WikiText-2 per head (small points) and per layer (large points, opacity proportional to depth) of the anchored momentum models with the decay gate at $C = 16$ from Table~\ref{table:derived-step-mom}. Crosses mark the mean over layers for each $\lambda$, and the dashed line is a linear fit of $\eta$ against $\log \theta$ through them.}
  \label{fig:eta-theta}
\end{figure}

\paragraph{Step and momentum of the heads.}
In the anchored momentum models with the decay gate and a fixed $\lambda$, heads with a small $\theta$ use more momentum, within and across models: in each model, the median $\eta$ falls from about $0.6$ in the quarter of heads with the smallest $\theta$ to about $0.3$ in the quarter with the largest, and the median $\eta$ over heads falls from about $0.45$ at $\lambda = 0.001$ to $0.32$ at $\lambda = 0.1$, as shown for $C = 16$ in Figure~\ref{fig:eta-theta}.
The gate $\sigma_t$ saturates at small $\lambda$: its $90$th percentile over heads exceeds $0.91$ at $\lambda \leq 0.01$, so these heads take nearly the largest step $\lambda$ allows, and it is $0.65$ at $\lambda = 0.1$ and $C = 16$.
Both are consistent with the momentum panels of Figure~\ref{fig:anchored-gd-summary}: the loss is lowest at the edge of the stable region, and since momentum amplifies the step by $1/(1-\eta)$, the rate improves with $\eta$ at small $\theta$ and the largest stable $\theta$ falls with $\eta$.

\paragraph{Stability of momentum.}
Momentum diverges at smaller $\lambda$ than anchored GD, as shown in Figure~\ref{fig:lm-landscape}, because it applies the gradient of position $t$ with a total weight $w_t \geq 1$ within the chunk, so its stability condition \eqref{eqn:mom-third-strict} bounds $\lambda_{\max}\big(\sum_t \theta_t w_t k_t k_t^\top\big) \geq \lambda_{\max}\big(\sum_t \theta_t k_t k_t^\top\big)$, the quantity anchored GD bounds in \eqref{eqn:chunk-stability}.
With the stability-aware $\lambda_{[k]}$, the median $\bar\lambda$ of momentum is below that of GD at every $C$, with and without the decay gate, as shown in Table~\ref{table:derived-lambda}.

\paragraph{Gate parameterization.}
Our decay gate follows Gated DeltaNet, as described in Appendix~\ref{appendix:chunkwise-gd}.
With a plain sigmoid gate, $\alpha_t = \sigma(w^\top x_t)$, no model diverged for any $\lambda$ in the grid, but averaged over the configurations at which neither gate diverged, the sigmoid gate raised WikiText perplexity by $1.75$ and LAMBADA perplexity by $8.99$, and lowered average accuracy by $0.59$ points.
With the gate of Gated DeltaNet, some heads decay much more slowly: in the GD models at $\lambda \in \{0.01, 0.1\}$, the 90th percentile over heads of the half-life of the median gate is $760$ to $3{,}200$ tokens, against $28$ to $80$ tokens with the sigmoid gate.
In the stability condition of Section~\ref{sec:derived-step}, a faster decay lowers the left side by shrinking the weights of the keys, while the right side $1 + P$ cannot fall below $1$, which is consistent with no sigmoid-gate model diverging.

\paragraph{Conditioning by memory horizon.}
In the gated models, we split the heads by the half-life of their median gate.
The $24\%$ to $32\%$ of heads with a half-life above $100$ tokens have an effective rank of $27$ to $38$ and a median $\kappa$ of $497$ to $698$.
The other heads have an effective rank of $61$ to $70$ and a median $\kappa$ of $177$ to $242$.
Heads that retain long context therefore concentrate their keys in few directions, as all heads do without the gate.

\begin{table}[H]
  \caption{Condition number $\kappa$ and effective rank of the key covariance $\mathbf{H} = \mathbb{E}[k_t k_t^\top]$ in the models with the stability-aware $\lambda_{[k]}$, measured per head over 65{,}536 WikiText-2 test tokens. The minimum and median are taken over the 176 heads (22 memory layers, 8 heads) of each model. The effective rank (erank) is $\exp(-\sum_i p_i \log p_i)$ with $p_i = \lambda_i / \operatorname{tr}\mathbf{H}$~\cite{roy2007effective}, out of the key dimension $d_k = 128$. By Propositions~\ref{prop:anch-gd-convergence} and~\ref{prop:anch-spectrum}, $\kappa$ sets the $O(\kappa)$ iteration complexity of both methods. The optimum $c^\star = 2\kappa / (\kappa + 1)$ of Section~\ref{sec:derived-step} minimizes the rate of anchored GD without the decay gate, where it is at least $1.937$ in every head, at the smallest $\kappa = 31$ for $C = 64$.}
  \label{table:key-kappa}
  \begin{center}
    \begin{small}
        \setlength{\tabcolsep}{4.5pt}
        \begin{tabular}{@{}c|ccc|ccc|ccc|ccc@{}}
          \toprule
          & \multicolumn{6}{c|}{\bfseries Anchored GD} & \multicolumn{6}{c}{\bfseries Anchored momentum} \\
          & \multicolumn{3}{c|}{no gate} & \multicolumn{3}{c|}{decay gate} & \multicolumn{3}{c|}{no gate} & \multicolumn{3}{c}{decay gate} \\
          \bfseries $C$ & \makecell{min \\ $\kappa$} & \makecell{median \\ $\kappa$} & \makecell{median \\ erank} & \makecell{min \\ $\kappa$} & \makecell{median \\ $\kappa$} & \makecell{median \\ erank} & \makecell{min \\ $\kappa$} & \makecell{median \\ $\kappa$} & \makecell{median \\ erank} & \makecell{min \\ $\kappa$} & \makecell{median \\ $\kappa$} & \makecell{median \\ erank} \\
          \midrule
          16  & 68  & 1{,}130 & 31 & 33 & 279 & 55 & 16 & 1{,}218 & 29 & 15 & 290 & 58 \\
          32  & 43  & 1{,}126 & 29 & 27 & 280 & 59 & 22 & 1{,}184 & 30 & 19 & 269 & 61 \\
          64  & 31  & 1{,}426 & 29 & 28 & 278 & 61 & 18 & 1{,}336 & 30 & 11 & 232 & 63 \\
          128 & 248 & 1{,}268 & 29 & 37 & 252 & 63 & 25 & 1{,}026 & 31 & 12 & 235 & 65 \\
          \bottomrule
        \end{tabular}
    \end{small}
  \end{center}
\end{table}

\begin{table}[H]
  \caption{Fraction of chunks in which the clip in \eqref{eqn:mean-step} binds, so that $\theta_t \neq \sigma_t \bar\lambda$, measured over 65{,}536 WikiText-2 test tokens.}
  \label{table:clip-binds}
  \begin{center}
    \begin{small}
        \begin{tabular}{@{}c|cc|cc@{}}
          \toprule
          & \multicolumn{2}{c|}{\bfseries Anchored GD} & \multicolumn{2}{c}{\bfseries Anchored momentum} \\
          $C$ & no gate & decay gate & no gate & decay gate \\
          \midrule
          16  & $4.5\%$  & $0.3\%$ & $3.8\%$  & $0.4\%$ \\
          32  & $13.2\%$ & $1.0\%$ & $9.1\%$  & $1.4\%$ \\
          64  & $21.3\%$ & $3.8\%$ & $15.6\%$ & $3.9\%$ \\
          128 & $24.6\%$ & $8.5\%$ & $20.2\%$ & $9.3\%$ \\
          \bottomrule
        \end{tabular}
    \end{small}
  \end{center}
\end{table}

\begin{table}[H]
  \caption{Median over heads of the mean step $\bar\lambda$ of Section~\ref{sec:derived-step} in the models with the stability-aware $\lambda_{[k]}$. With the decay gate, the heads are split by the half-life of their median gate, as in Section~\ref{sec:discussion}~{\small\ding{186}}.}
  \label{table:derived-lambda}
  \begin{center}
    \begin{small}
        \begin{tabular}{@{}l|cccc|cccc@{}}
          \toprule
          & \multicolumn{4}{c|}{\bfseries Anchored GD} & \multicolumn{4}{c}{\bfseries Anchored momentum} \\
          $C$ & 16 & 32 & 64 & 128 & 16 & 32 & 64 & 128 \\
          \midrule
          No gate                       & $0.40$ & $0.23$ & $0.13$  & $0.078$ & $0.27$ & $0.17$  & $0.099$ & $0.059$ \\
          Decay gate, half-life $> 100$ tokens & $0.32$ & $0.16$ & $0.087$ & $0.069$ & $0.17$ & $0.094$ & $0.057$ & $0.038$ \\
          Decay gate, other heads       & $0.83$ & $0.82$ & $0.83$  & $0.83$  & $0.69$ & $0.71$  & $0.73$  & $0.71$ \\
          \bottomrule
        \end{tabular}
    \end{small}
  \end{center}
\end{table}

\FloatBarrier
\section{Limitations}
\label{appendix:limitations}

\begin{enumerate}
  \item Only two optimizers, anchored GD and anchored momentum, are analyzed and measured end-to-end. Adam and Muon are discussed in Section~\ref{sec:discussion}~{\small\ding{186}} but not analyzed or measured.
  \item The analysis assumes a linear internal model $f(k; S) = Sk$. Non-linear internal parameterizations such as TTT-MLP~\cite{sun2025learninglearntesttime} are not covered, though Section~\ref{sec:implications} discusses how gates and key normalization preserve the applicability of the linear-regime analysis.
  \item The propositions characterize expected chunk-to-chunk dynamics under $\mathbb{E}_{x, \varepsilon}$. High-probability and finite-sample bounds are not provided, so sample-path behavior can deviate from the expected convergence rates. In the synthetic task, this lowers the stable step at least for chunks smaller than $\operatorname{tr}\mathbf{H}/\lambda_{\max}$, as shown in Section~\ref{sec:validation-synthetic}.
  \item Language model pretraining uses a single run per configuration at a single scale (370M parameters, 15B tokens). Multiple seeds are prohibitive at this scale, so we prioritized the size of the grid over them, which leaves seed variance and scale dependence uncharacterized.
  \item The convergence rates of Propositions~\ref{prop:anch-gd-convergence}--\ref{prop:momentum-advantage} and the synthetic experiments do not include the decay gate. For the gate, only the stability conditions are derived, as detailed in Appendix~\ref{appendix:derived-step-impl}, and the effect of its parameterization on the stable range, discussed in Section~\ref{sec:discussion}~{\small\ding{185}}, is observed but not derived.
\end{enumerate}

\end{document}